\pdfoutput=1
\documentclass{article}
\usepackage[margin=1in, centering]{geometry}
\usepackage{graphicx}
\makeatletter
\newif\if@draft

\usepackage{import}
\usepackage{graphicx,color}
\usepackage{array,float}
\usepackage{url}
\usepackage{amstext,amssymb,amsmath}
\usepackage{amsthm}
\usepackage{mathtools}
\usepackage{bbm}
\usepackage{verbatim}
\usepackage{bm}
\usepackage{ulem}
\usepackage{hyperref}
\usepackage{thmtools,thm-restate}

\usepackage{algorithm}
\usepackage[noend]{algcompatible}
\usepackage[capitalise,nameinlink]{cleveref}
\usepackage[short]{optidef}

\if@draft
   \usepackage[colorinlistoftodos, textsize=scriptsize]{todonotes}
 \else
    \usepackage[disable]{todonotes}
\fi

\newcommand{\eps}{\varepsilon}
\newcommand{\Ex}{\mathbb{E}}

\renewcommand{\Re}{\mathbb{R}}

\newcommand{\one}{\mathbbm{1}}
\newcommand{\ud}{\mathrm{d}}

\newcommand{\remove}[1]{}
\newcommand{\ignore}[1]{}

\newtheorem{theorem}{Theorem}
\newtheorem{lemma}{Lemma}
\newtheorem*{lemma*}{Lemma}
\newtheorem{corollary}{Corollary}

\newtheorem{proposition}{Proposition}
\newtheorem{definition}{Definition}

\newenvironment{proof-sketch}{\noindent{\bf Sketch of Proof}
  \hspace*{1em}}{\qed\bigskip\\}
\newenvironment{proof-idea}{\noindent{\bf Proof Idea}
  \hspace*{1em}}{\qed\bigskip\\}
\newenvironment{proof-of-lemma}[1][{}]{\noindent{\bf Proof of Lemma {#1}}
  \hspace*{1em}}{\qed\bigskip\\}
\newenvironment{proof-of-proposition}[1][{}]{\noindent{\bf
    Proof of Proposition {#1}}
  \hspace*{1em}}{\qed\bigskip\\}
\newenvironment{proof-of-theorem}[1][{}]{\noindent{\bf Proof of Theorem {#1}}
  \hspace*{1em}}{\qed\bigskip\\}
\newenvironment{inner-proof}{\noindent{\bf Proof}\hspace{1em}}{
  $\bigtriangledown$\medskip\\}
\newenvironment{proof-attempt}{\noindent{\bf Proof Attempt}
  \hspace*{1em}}{\qed\bigskip\\}

\newenvironment{example*}[1][]{
  \ifthenelse{\isempty{#1}}{%
    \noindent \textbf{Example:}\hspace*{.05em}
  }{%
    \noindent \textbf{Example} ({#1})\textbf{:}\hspace*{.05em}
  }
}{%
  $\Diamond$ \bigskip
}

\def\Aldp[#1]{\mathcal{R}^{(#1)}}
\def\out[#1]{\mathcal{S}^{(#1)}}
\makeatother
\usepackage{booktabs}
\usepackage{microtype}
\expandafter\def\csname blx@file@alphabetic.dbx\endcsname{}
\expandafter\def\csname blx@file@biblatex-dm.cfg\endcsname{}
\usepackage[backend=biber,style=alphabetic,natbib=true,maxcitenames=99,maxbibnames=99,maxalphanames=6,minalphanames=6,url=false,doi=false,isbn=false]{biblatex}
\DeclareFieldFormat[misc]{title}{\iffieldundef{eprint}{\mkbibemph{#1}}{\mkbibquote{#1\isdot}}}
\appto{\bibsetup}{\emergencystretch=3em}

\title{Lower Bounds for Memorization, Privacy and Replicability from Not-So-Strong Data Processing Inequalities}
\author{Vitaly Feldman\\Apple \and Xin Lyu\footnote{Part of the research done while interning at Apple}\\Bytedance \and Kunal Talwar\\Apple}
\date{\today}

\makeatletter
\if@draft
\else
\fi
\let\ifdraftmode\if@draft
\makeatother
\providecommand{\KL}{D_{\mathrm{KL}}}
\providecommand{\TV}{d_{\mathrm{TV}}}
\providecommand{\dfn}{\coloneqq}
\providecommand{\hbin}{h_2}

\providecommand{\Good}{\mathsf{Good}}
\newcommand{\bP}{\mathbf{P}}
\newcommand{\mem}{\mathrm{mem}}

\newcommand{\Ber}{\mathrm{Ber}}

\makeatletter
\counterwithin{theorem}{section}
\let\c@lemma\c@theorem 
\let\c@proposition\c@theorem 
\let\c@corollary\c@theorem 
\let\c@definition\c@theorem 

\makeatother
\numberwithin{equation}{section}

\begin{document}
\maketitle

\begin{abstract}
Machine learning models are known to memorize significant amounts of information about their training data, including sensitive information that is irrelevant to the learning task. A natural approach to understand the amount of irrelevant memorization that is necessary for accurate learning is to lower bound the information that an accurate output must contain about its sample beyond the population parameters (or \emph{excess memorization} \cite{BrownBFST21-memorization}). Such lower bounds are known for several classification problems \citep{FeldmanKL25-memorization}, and \citet{Livni23-information} gives a lower bound of $\widetilde\Omega(d/(n\alpha^2)^5)$ on excess memorization for $d$-dimensional Boolean mean estimation with error $\alpha$.

We introduce a simple approach for proving lower bounds on excess memorization in estimation problems based on the strong data processing inequality (SDPI) framework in~\cite{FeldmanKL25-memorization}. In contrast to the two SDPIs used there, we use a single SDPI between the population parameter and the sample. The contraction coefficient of this SDPI tends to one as the sample size grows, but we observe that this weak contraction suffices when the prior's uncertainty about the parameter is high. Using this approach we derive simple proofs of lower bounds for mean estimation, top-$k$ selection and principal component analysis (PCA). For example, estimating the means of $d$ independent Boolean coordinates with average error $\alpha$ from $n$ samples requires excess memorization $\Omega(d/(n\alpha^2))$.

As an application, we obtain simple lower bounds for private and replicable algorithms. Using existing information upper bounds for differentially private algorithms and a simple new upper bound for replicable ones, we recover the known private lower bounds for mean estimation, top-$k$ selection and PCA, and the known replicable lower bounds for mean estimation. We also give new lower bounds for replicable selection and PCA. In particular, for a constant replicability parameter, selecting $k$ out of $m$ coordinates with accuracy $\alpha$ requires $\Omega(k\log^2(m/k)/\alpha^2)$ samples, and rank-one Gaussian PCA requires a number of samples that is quadratic in the dimension.
\end{abstract}

\section{Introduction}\label{sec:intro}

Training data extraction attacks show that modern machine learning models memorize a significant fraction of their training data, including information that is sensitive and not relevant to the learning task~\cite{CarliniTWJHLRBSEOR21-extracting,NasrCHJCICWTL25-extraction}. Such memorization can lead to privacy violations, and it motivates the study of how much memorization is necessary for accurate learning (as opposed to being an artifact of the learning algorithm). The approach in \cite{BrownBFST21-memorization} measures the memorization of an algorithm by the information that its output contains about its sample beyond the information about the population from which the sample was drawn (referred to as \emph{excess memorization}). As shown in \cite{BrownBFST21-memorization}, for some natural prediction problems every sufficiently accurate algorithm must encode essentially all the information about a large subset of its training examples. The proofs of these lower bounds rely on strong data processing inequalities (SDPIs). The analysis in \cite{FeldmanKL25-memorization} gives a general connection between SDPIs and excess memorization and shows trade-offs between the number of samples and excess memorization for Gaussian and Boolean cluster classification problems.

Formally, for a fixed data distribution $\mathcal D$ and a sample $S\sim\mathcal D^n$, the excess memorization of an algorithm $\mathcal A$ is the mutual information $I(\mathcal A(S);S)$. Excess memorization is also a natural quantity in its own right. A long line of work formalizes the intuition that learning algorithms that use little information about their sample generalize, from the PAC-Bayes framework~\cite{McAllester98-pacbayes} to generalization bounds based on max-information~\cite{DworkFHPRR15-holdout} and on the mutual information $I(\mathcal A(S);S)$ itself~\cite{RussoZou16-bias} (see Section~\ref{sec:related} for more details). In addition, other constraints on a learning algorithm may restrict the amount of information the algorithm can extract about the dataset. In such cases, which include differential privacy and replicability, lower bounds on excess memorization may have direct implications for the sample complexity of constrained learning (see Section~\ref{sec:applications}).

The lower bounds in \cite{BrownBFST21-memorization,FeldmanKL25-memorization} are for prediction problems. Much less is known about excess memorization for estimation problems, even the most basic ones. Motivated by the generalization properties of mutual information, \citet{Livni23-information} examines the mutual information between the output model and the sample in stochastic convex optimization, and shows that dimension-dependent mutual information is necessary for true risk minimization. In our notation, his construction gives the lower bound $\widetilde\Omega(d/(n\alpha^2)^5)$ for estimating the means of $d$ independent $\pm1$ coordinates with expected squared error $\alpha^2$ averaged over the coordinates~\cite[Theorem~3]{Livni23-information}. The proof of this bound is a rather involved adaptation of the fingerprinting codes technique from differential privacy~\cite{BunUV14-fingerprinting}.

More generally, many learning problems require solving basic estimation problems, and therefore lower bounds for estimation are useful for understanding learning. One example is the standard reduction from mean estimation to stochastic convex optimization mentioned above (see, e.g.,~\cite{BassilyST14-erm}). Another well-known connection is that proper agnostic learning of a class of $m$ hypotheses is the problem of selecting, out of $m$ coordinates, one whose mean is nearly the largest (see, e.g.,~\cite{KasiviswanathanLNRS11-privately}).

The lower bounds in \cite{FeldmanKL25-memorization} combine two SDPIs. An SDPI between a fresh example $X$ and the sample $S$ states that every output $U=\mathcal A(S)$ computed from the sample $S$ contains much less information about the example $X$ than about the sample (i.e.~$I(U;X)\ll I(U;S)$). Since an accurate prediction requires information about the $X$, the output must contain a large amount of information about the sample. An SDPI between the population parameter $\theta$ and the sample $S$ shows, in the same way, that only a fraction of this information is about the parameter $\theta$, and the rest is excess memorization. The resulting lower bound is proportional to one minus the contraction coefficient of the second SDPI, and in the problems studied in~\cite{FeldmanKL25-memorization} this coefficient is bounded away from one. In estimation problems, however, the sample needed to achieve sufficient accuracy is highly informative about the parameter, and therefore the contraction coefficient of the SDPI between them tends to one as the sample size grows. Thus lower bounds depend on the rate at which the coefficient approaches one, a quantity which has not been investigated in this context. In addition, contraction coefficients can be hard to estimate analytically, with many existing analyses providing only constant-factor approximations. Such bounds cannot be used for estimation problems.

\subsection{Our contributions}\label{sec:contribution}

We give asymptotically tight memorization lower bounds for mean estimation (Gaussian and Boolean), top-$k$ selection and rank-one Gaussian PCA. Our approach is based on a single SDPI, between the population parameter and the sample, together with a lower bound on the information that the output contains about the parameter (or about the ordering of its coordinates for selection). The latter typically follows directly from the accuracy guarantee. Our lower bounds rely on the observation that for these estimation problems one can establish an SDPI whose contraction coefficient is $1-\Theta(1/n)$. This gives a lower bound of order $1/n$ times the information that sufficient accuracy requires, and this turns out to be essentially tight (see Section~\ref{sec:tightness} for matching upper bounds). We describe the specific results below and summarize them in Table~\ref{tab:bounds}.

We first consider mean estimation. For product Bernoulli distributions we measure the average absolute error per coordinate, and for Gaussian distributions with identity covariance we measure the Euclidean error. Specifically, we show that, for a suitable prior, an algorithm with error $\alpha$ must have excess memorization of order $d/(n\alpha^2)$ and $d^2/(n\alpha^2)$, respectively (Thms.~\ref{thm:boolean-memorization} and~\ref{thm:gaussian-memorization}). The bound for product Bernoulli distributions also applies to algorithms with small expected error, and therefore in the setting of \cite[Theorem~3]{Livni23-information} our bound improves the lower bound $\widetilde\Omega(d/(n\alpha^2)^5)$ to $\Omega(d/(n\alpha^2))$. Both bounds are tight up to a constant factor when $n$ is above the sample complexity without privacy, as can be seen by adding Gaussian noise to the empirical mean (Prop.~\ref{prop:mean-memorization-upper} in Section~\ref{sec:tightness}).

We next consider the problem of selecting $k$ out of $m$ coordinates whose means are all at least the $k$-th largest mean minus $\alpha$, a problem known as ``private selection'' in the DP literature (see, e.g.,~\cite{SteinkeUllman17-selection}). Selection is closely related to sparse mean estimation, such as estimating the mean of a Gaussian distribution with at most $k$ nonzero coordinates (see, e.g.,~\cite{CaiWZ21-cost}). We show that, for a suitable prior over product Bernoulli distributions, any algorithm that solves this problem must have excess memorization $\Omega(k\log^2(m/k)/(n\alpha^2))$ (Thm.~\ref{thm:selection-memorization}). For $k=1$, this gives the lower bound $\Omega(\log^2m/(n\alpha^2))$ on the excess memorization of proper agnostic learning of a class of $m$ hypotheses (see the remark after Thm.~\ref{thm:selection-memorization}).

As an additional application of our techniques we consider PCA for the spiked covariance model $I_d+\gamma vv^\top$, where $v$ is an unknown unit vector and the spike $\gamma\in(0,1]$ is known. We measure the loss of an output direction by the variance that it fails to capture. We show that loss $\alpha$ requires excess memorization $\Omega(d^2/(n\gamma\alpha))$ (Thm.~\ref{thm:pca-memorization}).

\subsubsection{Applications to privacy and replicability}\label{sec:applications}

Our memorization lower bounds directly imply lower bounds for private and replicable algorithms. Differential privacy requires the distribution of the output to change little when one example in the sample is replaced by another~\cite{DworkMNS06-calibrating}. Replicability requires two executions of the algorithm on independent samples from the same distribution, using the same internal randomness, to produce the same output with high probability~\cite{ImpagliazzoLPS22-reproducibility,GhaziKM21-user-level}. Both requirements can substantially increase the number of samples needed for estimation. For example, estimating the means of $d$ independent Boolean coordinates to within a small constant error in every coordinate requires only $O(\log d)$ samples. Under approximate differential privacy~\cite{DworkKMMN06-ourdata} the same task requires $\widetilde\Omega(\sqrt d)$ samples~\cite{BunUV14-fingerprinting}, and under constant replicability it requires $\widetilde\Omega(d)$ samples~\cite{BunGHI23-stability,HopkinsIKLY24-replicability}. While the two notions are known to be related~\cite{BunGHI23-stability}, these lower bounds use separate and somewhat different arguments (fingerprinting codes for privacy, and adaptations of fingerprinting or geometric arguments for replicability). Further, the reduction from replicability to approximate differential privacy~\cite[Theorem~3.1]{BunGHI23-stability} does not preserve the tightness of the lower bounds.

To derive our applications to differential privacy we rely on a known observation that the output of a differentially private algorithm contains a limited amount of information about its sample~\cite{McGregorMPRTV10-twoparty}. For approximate differential privacy the connection was not previously stated formally although the discrete distribution case is mentioned briefly in~\cite{BrownBFST21-memorization,FeldmanKL25-memorization}. We include a sharpening of that discrete distribution argument and also a different argument for continuous domains that instead relies on the size of the (discretized) output. For replicability, we demonstrate that it is easy to convert a replicable algorithm into one having low excess memorization while at most doubling its sample complexity.

\paragraph*{Mean estimation.} For product Bernoulli and Gaussian means we obtain the private lower bounds $\Omega(\sqrt d/(\alpha\eps))$ and $\Omega(d/(\alpha\eps))$ for sufficiently small $\delta$, and the replicable lower bounds $\Omega(d/(\alpha^2\rho\log(1/\rho)))$ and $\Omega(d^2/(\alpha^2\rho\log(1/\rho)))$ (Cor.~\ref{cor:boolean-lower} and Thm.~\ref{thm:gaussian-lower}). The private bounds recover the polynomial rates of the fingerprinting-based bounds~\cite{BunUV14-fingerprinting,SteinkeUllman15-pure-approx,KamathLSU19-distributions}. For a constant replicability parameter, the replicable bounds recover the lower bounds for Gaussian means~\cite{HopkinsIKLY24-replicability} and for product Bernoulli means with average error~\cite[Theorem~B.8]{HopkinsLYY25-rl} (without the $\log^6d$ factor lost in the latter). In this regime both of our replicable bounds are tight by the upper bound in~\cite[Corollary~4.39]{HopkinsIKLY24-replicability}.

\paragraph*{Selection.} We obtain the approximate privacy lower bound $\Omega(\sqrt k\log(m/k)/(\alpha\eps))$ and a lower bound of $\Omega(k\log^2(m/k)/(\alpha^2\rho\log(1/\rho)))$ samples for $\rho$-replicable selection (Thm.~\ref{thm:selection-lower}). Our lower bound holds for every $k$ and already for independent coordinates. For $k=1$ and correlated coordinates, the bound $\widetilde\Omega(\log^2 m/(\alpha^2\rho^2))$ follows from the lower bound for replicable agnostic learning~\cite[Theorem~B.9]{HopkinsLYY25-rl}.

\paragraph*{PCA.} We recover the known private lower bound $\Omega(d/(\gamma\alpha)+d/(\eps\sqrt{\gamma\alpha}))$~\cite{LiuKJO22-dppca,CaiXZ24-dppca,LiCXZ24-federated-pca}, and obtain the lower bound $\Omega(d^2/(\gamma\alpha\rho\log(1/\rho)))$ for $\rho$-replicable PCA (Thm.~\ref{thm:pca-lower}). By choosing $\gamma$ proportional to $\alpha$ we also obtain the private lower bound $\Omega(d/(\eps\alpha))$ and the replicable lower bound $\Omega(d^2/(\alpha^2\rho\log(1/\rho)))$ for PCA over all Gaussians with covariance between $I_d$ and $2I_d$ (Cor.~\ref{cor:pca-gap-free}).

\paragraph*{Comparison with the reduction to differential privacy.} Replicable lower bounds can also be derived from private ones using the reduction from replicability to approximate differential privacy~\cite[Theorem~3.1]{BunGHI23-stability}. This reduction increases the number of samples by a factor of $O(\log(1/\delta))$ for constant $\eps$ and failure probability. Therefore the replicable lower bounds that it gives are, up to this factor, the square roots of ours (for example, $\Omega(\sqrt d/(\alpha\log(1/\delta)))$ for product Bernoulli means instead of $\Omega(d/\alpha^2)$). See Section~\ref{sec:reduction-comparison} for details.

\begin{table}[t]
\centering
\renewcommand{\arraystretch}{1.35}
\begin{tabular}{lccc}
\toprule
Problem and error & Memorization & Private samples & Replicable samples\\
\midrule
Boolean means, $\|\cdot\|_1/d$ & $\displaystyle\frac{d}{n\alpha^2}$ & $\displaystyle\frac{\sqrt d}{\alpha\eps}$ & $\displaystyle\frac{d}{\alpha^2}$\\[8pt]
Gaussian means, $\|\cdot\|_2$ & $\displaystyle\frac{d^2}{n\alpha^2}$ & $\displaystyle\frac{d}{\alpha\eps}$ & $\displaystyle\frac{d^2}{\alpha^2}$\\[8pt]
Top-$k$ selection & $\displaystyle\frac{k\log^2(m/k)}{n\alpha^2}$ & $\displaystyle\frac{\sqrt k\log(m/k)}{\alpha\eps}$ & $\displaystyle\frac{k\log^2(m/k)}{\alpha^2}$\\[8pt]
Rank-one PCA, lost variance & $\displaystyle\frac{d^2}{n\gamma\alpha}$ & $\displaystyle\frac{d}{\eps\sqrt{\gamma\alpha}}$ & $\displaystyle\frac{d^2}{\gamma\alpha}$\\[3pt]
\bottomrule
\end{tabular}
\caption{Our lower bounds, up to absolute constant factors, for accuracy $\alpha$ and failure probability $1/100$. Gaussian means are for identity covariance, and the memorization column refers to the priors used in our proofs. The private column gives only the term that depends on the privacy parameters, for sufficiently small $\delta$; the formal statements give the exact conditions. The replicable column is for a constant replicability parameter; for replicability parameter $\rho$ the bounds are multiplied by $1/(\rho\log(1/\rho))$. The PCA bounds are for covariance $I_d+\gamma vv^\top$ with $0<\gamma\le1$ and $\alpha$ at most a small constant times $\gamma$.}
\label{tab:bounds}
\end{table}

\subsection{Overview of the approach}\label{sec:overview}

To lower bound the excess memorization $I(U;S)$ of an algorithm with output $U$ for the worst distribution in a family, we draw a population parameter $\theta$ from a prior, draw a sample $S$ of $n$ independent observations conditional on $\theta$, and lower bound the average excess memorization $I(U;S\mid\theta)$. By the chain rule, $I(U;S)=I(U;S,\theta) = I(U;\theta)+I(U;S\mid\theta)$ (since $U$ depends on $\theta$ only through $S$). Thus the data processing inequality $I(U;\theta)\le I(U;S)$ only implies that excess memorization is nonnegative. An SDPI for the pair $(\theta,S)$ with contraction coefficient $\eta<1$ states that $I(U;\theta)\le\eta I(U;S)$ for every output $U$ computed from $S$. Rearranging, we get that
\begin{align}
    I(U;S\mid\theta)\ge\frac{1-\eta}{\eta}\,I(U;\theta). \label{equ: SDPI-intro}
\end{align}
This is the basic approach from~\cite{FeldmanKL25-memorization} that we follow. However, our framework differs in that we only use \Cref{equ: SDPI-intro} in the regime where $\eta$ is close to one, and we lower bound $I(U;\theta)$ directly from the accuracy guarantee.

\paragraph*{Mean estimation.} For mean estimation and selection, we start with a Gaussian prior on $\theta$, namely $\theta \sim N(0, \sigma^2 I_d)$. The observations are $n$ i.i.d.~examples $X_{1:n}\sim N(\theta, I_d)^n$. Since the sample mean is a sufficient statistic, we can assume that the algorithm receives $\overline X\sim N(\theta,\frac1n I_d)$. Every accurate estimate $\hat\theta$ satisfies
\begin{align*}
    I(\hat{\theta};\theta) = \Omega(d).
\end{align*}
At the same time, the pair $(\theta,\overline X)$ satisfies an SDPI with contraction coefficient
\begin{align*}
    \eta=\frac{n\sigma^2}{1+n\sigma^2},
\end{align*}
the squared correlation coefficient between $\theta_j$ and $\overline X_j$ (Thm.~\ref{thm:gaussian-sampling-sdpi}). The SDPI is a property of the channel $\theta\to\overline X$, and therefore it holds \emph{regardless} of how $\overline X$ is processed to produce $\hat\theta$. Since $(1-\eta)/\eta=1/(n\sigma^2)$, \Cref{equ: SDPI-intro} gives that for a constant $\sigma$,
\begin{align*}
    I(\hat{\theta}; \overline{X}\mid \theta) \ge \frac{I(\hat\theta;\theta)}{n\sigma^2} = \Omega\left( \frac{d}{n} \right).
\end{align*}
For Euclidean error $\alpha$, choosing $\sigma$ of order $\alpha/\sqrt d$ gives the lower bound $\Omega(d^2/(n\alpha^2))$ (Thm.~\ref{thm:gaussian-memorization}), which is tight up to a constant factor (see Section~\ref{sec:mean-tightness}).

The same SDPI applies to Boolean observations. If $Y\sim N(\theta_j,1)$, then $\one\{Y\ge0\}$ is a Bernoulli variable with mean $\Phi(\theta_j)$, where $\Phi$ is the cumulative distribution function of the standard Gaussian distribution. Thus thresholding the Gaussian observations at zero gives a sample from the product Bernoulli distribution with means $\Phi(\theta_1),\ldots,\Phi(\theta_d)$. (In Theorems~\ref{thm:probit-channel} and~\ref{thm:boolean-memorization} we denote this Gaussian parameter by $G$ and the means by $\theta_j=\Phi(G_j)$.) The Boolean sample is a function of the Gaussian sample, and therefore the SDPI with coefficient $n\sigma^2/(1+n\sigma^2)$ also holds for it (Thm.~\ref{thm:probit-channel}). We choose $\sigma$ to be a large multiple of the target error $\alpha$, measured as the average absolute error over the coordinates. Then most of the means $\Phi(\theta_j)$ are at distance of order $\sigma$ from $1/2$, and an estimate with average error $\alpha$ must recover the signs of most of the coordinates of $\theta$. Therefore its output contains $\Omega(d)$ information about $\theta$, and the SDPI gives the lower bound $\Omega(d/(n\alpha^2))$ on its excess memorization (Thm.~\ref{thm:boolean-memorization}).

\paragraph*{Selection.} The selection lower bound follows by tuning the parameters of the Gaussian channel. To describe the idea, suppose that the accuracy is a small constant and that we draw $\theta_1,\dots,\theta_m$ independently from $N(0,\sigma^2)$ with $\sigma^2$ of order $1/\log m$. With this smaller variance, there are \emph{constant} thresholds $c_1>c_2$ such that $\Pr[\theta_i\ge c_1]\approx1/\sqrt m$ and $\Pr[\theta_i\ge c_2]\approx m^{-1/4}$. Therefore, with high probability, about $\sqrt m$ coordinates $i$ satisfy $\theta_i\ge c_1$, and \emph{at most} about $m^{3/4}$ coordinates $j$ satisfy $\theta_j\ge c_2$. Assuming $k\le\sqrt m$, if the algorithm selects $k$ coordinates $T$ whose means are within $c_1-c_2$ of the $k$-th largest mean, then all of them are among the at most $m^{3/4}$ coordinates with $\theta_j\ge c_2$. Given $\theta$, describing such a set takes about $(k/4)\log m$ fewer nats than describing an arbitrary set of $k$ coordinates out of $m$, and therefore $I(T;\theta)=\Omega(k\log m)$ (Lemma~\ref{lem:ordering-information}).

Since $T$ is computed from the sample $X_{1:n}$, the SDPI for this Gaussian prior gives
\begin{align*}
    I(T;X_{1:n}\mid \theta) \ge \frac{I(T;\theta)}{n\sigma^2} = \Omega\left(\frac{k\log^2 m}{n}\right).
\end{align*}
As for means, thresholding the observations at zero gives the same lower bound for product Bernoulli distributions, and Theorem~\ref{thm:selection-memorization} states it for every $k$, with $\log(m/k)$ in place of $\log m$. This bound is tight up to a constant factor when $k\le m^{1-c}$ for a constant $c>0$ (see Section~\ref{sec:selection-tightness}).

\paragraph*{PCA.} For PCA, we draw $\theta\sim N(0,\sigma^2I_{d-1})$ as in mean estimation and parameterize a unit vector near the first basis vector by $v_\theta=(1,\theta)/\sqrt{1+\|\theta\|_2^2}$, so that each observation comes from $N(0,I_d+\gamma v_\theta v_\theta^\top)$. Because $\theta$ enters through the covariance of the observations rather than their mean, the observations are no longer jointly Gaussian with $\theta$, and the Gaussian channel SDPI does not apply.

Instead, we prove an approximate SDPI for any output $U$ computed from the sample $S$ using the gradient of the sample log-density with respect to $\theta$ (the \emph{score} of the sample). Under a Gaussian prior, the Gaussian log-Sobolev inequality bounds $I(U;\theta)$ in terms of how sensitively the output distribution varies with $\theta$, measured by the conditional mean of the score given $(\theta,U)$. Because the score has mean zero given $\theta$, conditioning on $U$ can shift its mean only to the extent that $U$ depends on $S$ given $\theta$. For a sub-Gaussian score, the Donsker--Varadhan variational formula bounds this shift directly in terms of $I(U;S\mid\theta)$. In the spiked covariance model, however, each observation contributes a product of two independent Gaussian projections (one along $v_\theta$ and one orthogonal to it), so the score is not sub-Gaussian. Conditioning on the projections along $v_\theta$ makes the score centered Gaussian with variance proportional to the sum of their squares. Restricting the score to the high-probability event that this sum is at most a constant multiple of $n$ restores sub-Gaussianity at the cost of a small additive error, yielding the approximate SDPI (Lemma~\ref{lem:pca-sdpi})
\[
    I(U;\theta)\le O(n\gamma^2\sigma^2)\,I(U;S\mid\theta)+O(\gamma^2\sigma^2d).
\]

Finally, a projector with loss at most $\alpha$ has squared Frobenius distance $O(\alpha/\gamma)$ from $v_\theta v_\theta^\top$, so its first row approximates $\theta$ with average squared error $O(\alpha/(\gamma d))$ per coordinate. Choosing $\sigma^2$ proportional to $\alpha/(\gamma d)$, an accurate projector must recover the signs of most coordinates of $\theta$, which are independent uniform bits. Letting $U\in\{0,1\}^{d-1}$ be the signs of the off-diagonal entries in its first row therefore gives $I(U;\theta)=\Omega(d)$. When $\alpha$ is at most a small constant times $\gamma$, the additive term $O(\gamma^2\sigma^2d)=O(\gamma\alpha)$ above is a small constant, and dividing by $O(n\gamma^2\sigma^2)=O(n\gamma\alpha/d)$ yields $I(U;S\mid\theta)=\Omega(d^2/(n\gamma\alpha))$ (Thm.~\ref{thm:pca-memorization}). This bound is tight up to a constant factor when $n$ is above the sample complexity without privacy (see Section~\ref{sec:pca-tightness}).

\paragraph*{Applications to privacy and replicability.} One can show that $(\eps,\delta)$-differentially private algorithms applied to $n$ \emph{independent} records from a discrete distribution $\mathcal D$ reveal at most $n[\eps^2/2+\delta(H(\mathcal D)+3)]$ information about the input sample, for $\eps\le1$ (Prop.~\ref{prop:discrete-privacy}). This (usually sharp) upper bound can be combined with our memorization lower bound to derive tight sample complexity lower bounds for private algorithms.

Let us illustrate the idea by applying the framework to the task of selection. Let $\delta>0$ be negligible, $\eps \in (0, 1)$, and $\mathcal A$ be an accurate $(\eps,\delta)$-DP algorithm for selection. On a fixed distribution $\mathcal D$ the records are independent, and therefore the excess memorization $\mem_n(\mathcal A,\mathcal D)=I(\mathcal A(S);S)$, where $S\sim\mathcal D^n$, is $O(\eps^2 n)$. At the same time, our memorization lower bound gives a product Bernoulli distribution $\mathcal D$ with $\mem_n(\mathcal A,\mathcal D)=\Omega(k\log^2 m/n)$ (Thm.~\ref{thm:selection-memorization}). Comparing the two bounds proves $n\ge \Omega\left(\frac{\sqrt{k}\log(m)}{\eps}\right)$. Following the same roadmap, one can derive the $\Omega(\sqrt{d}/\eps)$ lower bound for estimating the mean of $d$ Boolean coordinates (a.k.a.~one-way marginals).

 For relating memorization to replicability, we run the replicable algorithm on two independent samples with the same random seed. We output the common value if the two runs agree and an abstention symbol otherwise. We will refer to this procedure as the \emph{agreement test}. It decreases the success probability by at most the replicability parameter $\rho$, and its output has entropy at most $2\rho+\rho\log(1/\rho)$ conditional on the seed (and at most $3/e$ for every algorithm and every distribution). Thus a $\rho$-replicable algorithm that uses $n$ samples gives an accurate algorithm that uses $2n$ samples and has excess memorization $O(\rho\log(1/\rho))$ (Thm.~\ref{thm:agreement-test}). An important property of our approach is that the same memorization bound gives both the private and the replicable lower bounds, and that the proofs are short.

\subsection{Related work}\label{sec:related}

Information-based generalization bounds go back to Occam's razor~\cite{BlumerEHW87-occam}. The mutual information between the sample and the output of an algorithm was first used to bound generalization in adaptive data analysis, in the form of max-information~\cite{DworkFHPRR15-holdout}. \citet{RussoZou16-bias} derive generalization bounds in expectation from the mutual information itself, and numerous subsequent works strengthen and apply these bounds~\cite{RaginskyRTWX16-stability,XuRaginsky17-generalization,FeldmanSteinke18-calibrating,BuZV20-tightening}. The conditional mutual information (CMI)~\cite{SteinkeZ20-cmi} conditions on a larger ``ghost'' sample rather than on the population, and it roughly measures how well the training examples can be identified from the output. It is closely related to membership inference attacks~\cite{ShokriSSS17-membership,CarliniCNSTT22-membership,AttiasDHLR24-sco}.

Lower bounds on these quantities show the limitations of the resulting generalization bounds. For learning threshold functions, the known lower bounds on the mutual information scale at most logarithmically with the description length of the examples~\cite{BassilyMNSY18-little,NachumSY18-directsum,LivniMoran20-pacbayes}. For stochastic convex optimization, \citet{AttiasDHLR24-sco} show that every learner with excess error $\alpha$ in the $L^2$ Lipschitz-bounded setting has CMI $\Omega(1/\alpha^2)$. The CMI of an algorithm is at most $n\log2$, and therefore such lower bounds are incomparable to ours. Lower bounds on the information that the output contains about the sample also have implications for the size of the output and for the memory of streaming learning algorithms (see \cite{BrownBFST21-memorization} for a discussion of related notions such as representation complexity, time-space trade-offs for learning and information bottlenecks).

\citet{BunUV14-fingerprinting} use fingerprinting codes to prove lower bounds for releasing one-way marginals under approximate differential privacy, and \citet{SteinkeUllman15-pure-approx} obtain the optimal additional dependence on $\delta$ for this problem. \citet{SteinkeUllman17-selection} extend fingerprinting to top-$k$ selection, and \citet{KamathLSU19-distributions} use it for learning high-dimensional Gaussian and product distributions.

Information bounds for private algorithms on independent records go back to~\cite[Proposition~4.4]{McGregorMPRTV10-twoparty}. For pure differential privacy, the bound $n\eps^2/2$ follows from~\cite[Proposition~1.4 and Lemma~6.2]{BunSteinke16-zcdp} (see also~\cite{FeldmanSteinke18-calibrating} and~\cite[Lemma~12]{DuchiRogers19-lower}). \citet{CuffYu16-mi} relate differential privacy to mutual-information constraints. \citet{McGregorMPRTV10-twoparty} and \citet[Lemmas~18 and~19]{DuchiRogers19-lower} prove bounds for approximate differential privacy that depend on the size of the domain of a record and require additional conditions on $\delta$.

SDPIs~\cite[Chapter~33]{PolyanskiyWu24-itbook} are a standard tool for lower bounds in models where each user's data passes through a constrained channel, such as local differential privacy~\cite{DuchiJW13-local} and distributed estimation under communication constraints~\cite{BravermanGMNW16-communication}. In these models the SDPI is applied to the channel of each user, which in the regimes of interest contracts information by a factor bounded away from one. We use an SDPI for the whole sample in the central model, whose coefficient tends to one as the sample size grows.

\citet{ImpagliazzoLPS22-reproducibility} introduce the shared-randomness notion of replicability that we use. \citet{GhaziKM21-user-level} independently introduce the essentially equivalent notion of pseudo-global stability. \citet{BunGHI23-stability} give reductions between replicability, approximate differential privacy and perfect generalization, and prove quadratic separations between replicable and private algorithms for one-way marginals and agnostic learning. \citet{HopkinsIKLY24-replicability} determine the sample complexity of replicable mean estimation in the Euclidean norm and, up to logarithmic factors, in the maximum norm, including the optimal inverse-square dependence on the replicability parameter. \citet{HopkinsLYY25-rl} prove replicable lower bounds for mean estimation with normalized $\ell_1$ error and for agnostic learning, and give replicable best-arm identification by exponential weighting and correlated sampling. The agreement test (Section~\ref{sec:overview}) is related to the analysis of the collision probability of globally stable algorithms in~\cite{ChaseMY23-replicability} and to the information bounds for such algorithms in~\cite{PradeepNG22-stability}. We are not aware of previous lower bounds for replicable selection with $k>1$ or for replicable PCA.

Private PCA has been studied in the same spiked covariance model. \citet[Theorem~5.3]{LiuKJO22-dppca} prove the private lower bound mentioned above for pure differential privacy and the expected loss. \citet{CaiXZ24-dppca} extend it to $\delta$ exponentially small in $d$, and \citet[Theorem~3]{LiCXZ24-federated-pca} to polynomially small $\delta$. For Gaussian distributions with a known top eigenvalue, \citet[Theorem~6]{GuKTY26-streaming-pca} give a private algorithm whose sample complexity matches the gap-free private lower bound of Corollary~\ref{cor:pca-gap-free} up to polylogarithmic factors (for constant success probability).

\paragraph*{Organization.} In Section~\ref{sec:framework} we define excess memorization and SDPIs and show how an SDPI between the parameter and the sample gives a memorization lower bound. Sections~\ref{sec:means}, \ref{sec:selection} and~\ref{sec:pca} prove the memorization lower bounds for mean estimation, selection and PCA, each by combining an SDPI with a lower bound on the information that an accurate output contains about the parameter. In Section~\ref{sec:conversions} we bound the information that private and replicable algorithms reveal about their sample (with the proofs for privacy in Appendix~\ref{app:privacy-information}), and in Section~\ref{sec:consequences} we combine these bounds with the memorization lower bounds. Section~\ref{sec:tightness} proves matching upper bounds on excess memorization, Section~\ref{sec:discussion} discusses open questions, and Appendix~\ref{app:boosted} gives a version of the agreement test with a higher success probability.

\section{Excess memorization and SDPIs}\label{sec:framework}

In this section, we define excess memorization and SDPIs, show that an SDPI between the parameter and the sample gives a lower bound on excess memorization (Proposition~\ref{prop:sdpi-memorization}), recall the SDPI of a jointly Gaussian pair and the tensorization of SDPIs, and show that SDPIs are preserved by post-processing.

\paragraph*{Notation.}
All logarithms are natural, and information is measured in nats. We write $[d]=\{1,\ldots,d\}$ and denote by $\hbin(p)\dfn-p\log p-(1-p)\log(1-p)$ the binary entropy function, with $0\log0=0$. We use $\KL$ for relative entropy and $\TV$ for total variation distance, and we use the standard definitions and information inequalities from~\cite{PolyanskiyWu24-itbook}. Mutual information is defined through relative entropy for both discrete and continuous variables, while $H$ always denotes the Shannon entropy of a discrete variable.

\paragraph*{Average-case problems and excess memorization.}
Following \cite{BrownBFST21-memorization} (see also~\cite[Section~2]{FeldmanKL25-memorization}), for a data distribution $\mathcal D$ we define the \emph{excess memorization} of an algorithm $\mathcal A$ on $n$ samples as
\[
    \mem_n(\mathcal A,\mathcal D)\dfn I(\mathcal A(S);S),\qquad S\sim\mathcal D^n,
\]
where the randomness of $\mathcal A$ is independent of $S$. This definition captures and quantifies the intuition that an algorithm memorizes its sample when its output carries information about the sample (since $\mathcal D$ is fixed, all of this information is beyond the information about the data distribution).

We lower bound the excess memorization for the worst distribution in a family by averaging over a prior. An average-case problem $\bP=(\mathcal P_\theta)_{\theta\sim\Psi}$ consists of a family of data distributions $\mathcal P_\theta$ and a distribution $\Psi$ over the parameters, which we refer to as the prior. We first draw $\theta$ from $\Psi$ and then draw a sample $S=(X_1,\ldots,X_n)$ of $n$ records, independently from $\mathcal P_\theta$. An algorithm $\mathcal A$ outputs $U=\mathcal A(S)$ and may use randomness independent of $(\theta,S)$. Thus $\theta\to S\to U$ is a Markov chain. We define the excess memorization of $\mathcal A$ on $\bP$ as the average
\begin{equation}\label{eq:mem}
    \mem_n(\mathcal A,\bP)\dfn\Ex_{\theta\sim\Psi}\bigl[\mem_n(\mathcal A,\mathcal P_\theta)\bigr]=I(U;S\mid\theta)=I(U;S)-I(U;\theta),
\end{equation}
where the last equality follows from the chain rule and the conditional independence of $U$ and $\theta$ given $S$. In particular, $\mem_n(\mathcal A,\mathcal P_\theta)\ge\mem_n(\mathcal A,\bP)$ for some $\theta$ in the support of $\Psi$. The last expression in eq.~\eqref{eq:mem} shows that an output can carry much information about the sample through the information it carries about the parameter, and only the remaining information counts as excess memorization. Note that the records are independent conditional on $\theta$, although they need not be independent marginally.

\paragraph*{Strong data processing inequalities.}
Ordinary data processing implies that $I(U;\theta)\le I(U;S)$, which by itself gives only the trivial bound $\mem_n(\mathcal A,\bP)\ge0$. A strong data processing inequality (SDPI) quantifies the loss of information along a Markov chain.
\begin{definition}\label{def:sdpi}
Let $\eta\in[0,1]$. A pair $(V,W)$ of jointly distributed random variables satisfies an \emph{$\eta$-SDPI} if every Markov chain $V\to W\to U$ satisfies
\[
    I(U;V)\le\eta\, I(U;W).
\]
\end{definition}
Note that the definition concerns the given joint distribution of $(V,W)$ rather than all input distributions of a channel. For a channel $P_{V\mid W}$ with input distribution $P_W$, the contraction coefficient of relative entropy~\cite[Definition~33.10]{PolyanskiyWu24-itbook} is
\[
    \eta_{\mathrm{KL}}(P_W,P_{V\mid W})=\sup_{Q_W}\frac{\KL(Q_V\Vert P_V)}{\KL(Q_W\Vert P_W)},
\]
where $P_V$ and $Q_V$ are the output distributions of the channel on the input distributions $P_W$ and $Q_W$, and the supremum is over all $Q_W$ with $0<\KL(Q_W\Vert P_W)<\infty$. The pair $(V,W)$ satisfies an $\eta$-SDPI whenever the posterior channel $P_{V\mid W}$ with input distribution $P_W$ satisfies $\eta_{\mathrm{KL}}(P_W,P_{V\mid W})\le\eta$ (see also the display before~\cite[eq.~(33.14)]{PolyanskiyWu24-itbook}).
Since the posterior channel maps $P_{W\mid U}$ to $P_{V\mid U}$ and $P_W$ to $P_V$, it follows by applying the contraction of relative entropy to each $P_{W\mid U}$ and averaging over $U$.

The basic example of an SDPI is a jointly Gaussian pair, whose contraction coefficient is its squared correlation coefficient.
\begin{theorem}[{\cite[Example~33.7]{PolyanskiyWu24-itbook}}]\label{thm:gaussian-sdpi}
Let $(V,W)$ be jointly Gaussian real random variables with positive variances and correlation coefficient $r$. Then $(V,W)$ satisfies an $r^2$-SDPI.
\end{theorem}
The example there computes $\eta_{\mathrm{KL}}$ for the channel from $V$ to $W$, which gives the claim since the correlation coefficient is symmetric in $V$ and $W$.

Our lower bounds rely on the following consequence of an SDPI between the parameter and the sample. It is a variant of~\cite[Theorem~3.7]{FeldmanKL25-memorization} that uses a single SDPI and measures accuracy by the information about $\theta$ rather than about a fresh record (see the first step of the proof there).
\begin{proposition}\label{prop:sdpi-memorization}
Let $\bP$ be an average-case problem such that $(\theta,S)$ satisfies an $\eta$-SDPI for some $0<\eta<1$. Then every algorithm $\mathcal A$ satisfies
\[
    \mem_n(\mathcal A,\bP)\ge\frac{1-\eta}{\eta}\, I(\mathcal A(S);\theta).
\]
\end{proposition}
\begin{proof}
We derive as follows:
\[
    I(\mathcal{A}(S);S\mid \theta) = I(\mathcal{A}(S); S) - I(\mathcal{A}(S);\theta) \ge \left( \frac{1}{\eta} - 1\right) I(\mathcal{A}(S);\theta) = \frac{1-\eta}{\eta} I(\mathcal{A}(S);\theta).
\]

\end{proof}

\subsection{Tensorization and post-processing}

We now recall the standard tensorization property of SDPIs and show that SDPIs are also preserved by separate randomized maps of the two sides of a pair. Together these two properties take us from a pair of scalars to an entire sample.
\begin{theorem}[{\cite[Proposition~33.11]{PolyanskiyWu24-itbook}}]\label{thm:tensorization}
Let $(V_1,W_1),\ldots,(V_d,W_d)$ be independent copies of a pair $(V,W)$ that satisfies an $\eta$-SDPI. Then $((V_1,\ldots,V_d),(W_1,\ldots,W_d))$ satisfies an $\eta$-SDPI.
\end{theorem}
Polyanskiy and Wu state this result for the coefficient $\eta_{\mathrm{KL}}$, but their proof applies verbatim to the mutual-information form of Definition~\ref{def:sdpi}.

We will use the following lemma to pass from the sample mean to the entire sample and from Gaussian to thresholded observations.
\begin{lemma}\label{lem:sdpi-postprocessing}
Suppose that $(V,W)$ satisfies an $\eta$-SDPI. Let $V'=f(V,R_1)$ and $W'=g(W,R_2)$ for maps $f$ and $g$, where $R_1$, $R_2$ and $(V,W)$ are mutually independent. Then $(V',W')$ satisfies an $\eta$-SDPI.
\end{lemma}
\begin{proof}
Let $V'\to W'\to U$ be a Markov chain. We can write $U=h(W',R_3)$ for a map $h$ and randomness $R_3$ independent of $(V,W,R_1,R_2)$, since this realizes the same joint distribution of $(V',W',U)$. Then $V\to W\to U$ and $W\to W'\to U$ are Markov chains, and so is $V'\to V\to U$ since $R_1$ is independent of $(V,W,R_2,R_3)$. Therefore data processing and the SDPI for $(V,W)$ imply that
\[
    I(U;V')\le I(U;V)\le\eta\, I(U;W)\le\eta\, I(U;W'),
\]
as claimed.
\end{proof}

\section{Mean estimation}\label{sec:means}

In this section we prove memorization lower bounds for estimating the mean of a Gaussian distribution with identity covariance (Section~\ref{sec:gaussian-means}) and the mean of a product distribution on $\{0,1\}^d$ (Section~\ref{sec:boolean-means}). Each subsection has two parts. The first proves an SDPI between the parameter and the sample with coefficient $\eta=n\sigma^2/(1+n\sigma^2)$, where $\sigma$ is the scale of the prior, so that the factor $(1-\eta)/\eta$ in Proposition~\ref{prop:sdpi-memorization} is $1/(n\sigma^2)$. The second shows that an accurate estimate contains information about the mean that grows linearly with the dimension, as long as $\sigma$ is a sufficiently large constant multiple of the error allowed per coordinate. Since the factor $1/(n\sigma^2)$ grows as $\sigma$ decreases, we choose $\sigma$ proportional to this error. The two parts then give excess memorization of order $d^2/(n\alpha^2)$ for Gaussian means with Euclidean error $\alpha$ and of order $d/(n\alpha^2)$ for product Bernoulli means with average coordinate error $\alpha$ (matching upper bounds for both problems are proved in Section~\ref{sec:mean-tightness}). We also show that the latter bound applies to algorithms with small expected error.

\subsection{Gaussian mean estimation}\label{sec:gaussian-means}

We consider samples from $N(\theta,I_d)$ and measure the error of an estimate $U$ by $\|U-\theta\|_2$.

\paragraph*{The SDPI.} Using the sample mean as a sufficient statistic, we obtain the SDPI between a Gaussian parameter and an entire sample (this is the analogue for our model of the sample-mean computation in~\cite[Section~4.1]{FeldmanKL25-memorization}).
\begin{theorem}\label{thm:gaussian-sampling-sdpi}
Let $\sigma>0$ and $\theta\sim N(0,\sigma^2 I_d)$, and let $S=(X_1,\ldots,X_n)$ with $X_i=\theta+Z_i$ for $i\in[n]$, where $Z_1,\ldots,Z_n$ are independent $N(0,I_d)$ variables independent of $\theta$, and let $\bP$ denote the resulting average-case problem. Then $(\theta,S)$ satisfies an $\eta$-SDPI with
\[
    \eta=\frac{n\sigma^2}{1+n\sigma^2}.
\]
In particular, every algorithm $\mathcal A$ satisfies
\begin{equation}\label{eq:gaussian-memorization}
    \mem_n(\mathcal A,\bP)\ge\frac{I(\mathcal A(S);\theta)}{n\sigma^2}.
\end{equation}
\end{theorem}
\begin{proof}
We denote the sample mean by $\overline X=\frac1n\sum_{i\in[n]}X_i$ and similarly $\overline Z=\frac1n\sum_{i\in[n]}Z_i$. Then $\overline X=\theta+\overline Z$, and the residuals $X_i-\overline X=Z_i-\overline Z$ do not depend on $\theta$ and satisfy $\Ex[(Z_i-\overline Z)\overline Z^\top]=I_d/n-I_d/n=0$. By joint Gaussianity, the residuals $(X_i-\overline X)_{i\in[n]}$ are independent of $(\theta,\overline X)$. Thus $S$ is obtained from $\overline X$ by adding residuals that are independent of $(\theta,\overline X)$. By Lemma~\ref{lem:sdpi-postprocessing} (with the identity map on $\theta$), it suffices to show that $(\theta,\overline X)$ satisfies an $\eta$-SDPI.

The pairs $(\theta_j,\overline X_j)$ for $j\in[d]$ are independent copies of a jointly Gaussian pair with $\mathrm{Cov}(\theta_j,\overline X_j)=\sigma^2$, $\mathrm{Var}(\theta_j)=\sigma^2$ and $\mathrm{Var}(\overline X_j)=\sigma^2+1/n$. Their squared correlation coefficient is
\[
    \frac{\sigma^4}{\sigma^2(\sigma^2+1/n)}=\frac{n\sigma^2}{1+n\sigma^2}=\eta.
\]
Therefore, by Theorems~\ref{thm:gaussian-sdpi} and~\ref{thm:tensorization}, $(\theta,\overline X)$ satisfies an $\eta$-SDPI. Equation~\eqref{eq:gaussian-memorization} now follows from Proposition~\ref{prop:sdpi-memorization}, since $(1-\eta)/\eta=1/(n\sigma^2)$.
\end{proof}

\paragraph*{The information lower bound.} We now show that an accurate estimate contains information about $\theta$ proportional to the dimension when the prior has scale proportional to the error allowed per coordinate.

\begin{theorem}\label{thm:gaussian-memorization}
Let $d\ge1$ and $\alpha>0$, and let $\bP$ be the average-case problem with prior $\theta\sim N(0,(100\alpha^2/d)I_d)$ and data distributions $\mathcal P_\theta=N(\theta,I_d)$. Then every random variable $U\in\Re^d$ jointly distributed with $\theta$ such that
\[
 \Pr[\|U-\theta\|_2\le2\alpha]\ge\frac{19}{20}
\]
satisfies $I(U;\theta)\ge d/3$. In particular, if $U=\mathcal A(S)$ for an algorithm $\mathcal A$ and $S\sim\mathcal P_\theta^n$, then
\begin{equation}\label{eq:gaussian-mem-lower}
 \mem_n(\mathcal A,\bP)\ge\frac{d^2}{300n\alpha^2}.
\end{equation}
\end{theorem}
\begin{proof}
We compare the probability of the event $E=\{\|U-\theta\|_2\le2\alpha\}$ under the joint distribution of $(U,\theta)$ and under the product of their marginals, since $I(U;\theta)$ is the relative entropy between these two distributions. We denote $\sigma^2=100\alpha^2/d$ and let $\theta'$ be distributed as $\theta$ and independent of $U$. The density of $N(0,\sigma^2I_d)$ is at most $(2\pi\sigma^2)^{-d/2}$, and the volume of the Euclidean ball of radius $r$ in $\Re^d$ is at most $(2\pi e/d)^{d/2}r^d$ (since $\Gamma(x+1)\ge(x/e)^x$). Therefore, for every $u\in\Re^d$ and $r>0$,
\[
 \Pr[\|\theta'-u\|_2\le r]\le\left(\frac{er^2}{d\sigma^2}\right)^{d/2}.
\]
For $r=2\alpha$ the right-hand side is equal to $q\dfn(e/25)^{d/2}$. Thus $E$ has probability $q'\le q$ under the product distribution. By our assumption, it has probability $p'\ge19/20$ under the joint distribution.

By data processing for relative entropy, applied to the indicator of $E$, we get that
\begin{align*}
 I(U;\theta)
 &\ge\KL(\Ber(p')\Vert\Ber(q'))
 \ge p'\log\frac1{q'}-\log2\\
 &\ge\frac{19}{20}\log\frac1q-\log2
 =\frac{19d}{40}\log\frac{25}e-\log2
 \ge\frac d3,
\end{align*}
where the second inequality follows by dropping a nonnegative term and using $\hbin(p')\le\log2$, and the last inequality holds for every $d\ge1$. Substituting this bound and $\sigma^2=100\alpha^2/d$ into the memorization bound of Theorem~\ref{thm:gaussian-sampling-sdpi} (eq.~\eqref{eq:gaussian-memorization}), we obtain eq.~\eqref{eq:gaussian-mem-lower}.
\end{proof}

Proposition~\ref{prop:mean-memorization-upper} in Section~\ref{sec:mean-tightness} shows that the memorization lower bound of Theorem~\ref{thm:gaussian-memorization} is tight up to a constant factor whenever $n=\Omega(d/\alpha^2)$.

\subsection{Product Bernoulli mean estimation}\label{sec:boolean-means}

We now consider product Bernoulli distributions $\Ber(\theta_1)\otimes\cdots\otimes\Ber(\theta_d)$ on $\{0,1\}^d$ with mean $\theta\in[0,1]^d$, and we measure the error of an estimate $U$ by the normalized $\ell_1$ error $d^{-1}\|U-\theta\|_1$, that is, the average absolute error over the coordinates.

\paragraph*{The SDPI.} We obtain Bernoulli observations by thresholding Gaussian observations at zero. We denote by $\Phi$ and $\phi$ the cumulative distribution function and the density of the standard Gaussian distribution. If $Y\sim N(g,1)$, then $\one\{Y\ge0\}$ is a Bernoulli variable with mean $\Phi(g)$, and therefore a Gaussian prior on $g$ induces a prior on the mean. We refer to the distribution of $\Phi(G)$ for $G\sim N(0,\sigma^2)$ as the \emph{probit-normal prior} of scale $\sigma$. Note that for $\sigma=1$ this prior is uniform on $[0,1]$, since $\Phi(G)$ is then the probability integral transform of $G$.

Thresholding preserves the contraction coefficient of Theorem~\ref{thm:gaussian-sampling-sdpi}.
\begin{theorem}\label{thm:probit-channel}
Let $\sigma>0$, let $G_1,\ldots,G_d$ be independent $N(0,\sigma^2)$ variables, and let $\theta_j=\Phi(G_j)$ for $j\in[d]$. Conditional on $\theta$, let $S$ consist of $n$ independent samples from $\Ber(\theta_1)\otimes\cdots\otimes\Ber(\theta_d)$, and let $\bP$ denote the resulting average-case problem. Then $(\theta,S)$ satisfies an $\eta$-SDPI with
\[
    \eta=\frac{n\sigma^2}{1+n\sigma^2}.
\]
In particular, every algorithm $\mathcal A$ satisfies
\begin{equation}\label{eq:bernoulli-memorization}
    \mem_n(\mathcal A,\bP)\ge\frac{I(\mathcal A(S);\theta)}{n\sigma^2}.
\end{equation}
\end{theorem}
\begin{proof}
Let $Z_{ij}$, for $i\in[n]$ and $j\in[d]$, be independent $N(0,1)$ variables independent of $G=(G_1,\ldots,G_d)$, and let $Y_{ij}=G_j+Z_{ij}$. Conditional on $G$, the indicators $\one\{Y_{ij}\ge0\}$ are independent and
\[
    \Pr[Y_{ij}\ge0\mid G]=\Pr[Z_{ij}\ge-G_j\mid G]=\Phi(G_j).
\]
Thus we obtain the joint distribution of $(\theta,S)$ from the Gaussian model of Theorem~\ref{thm:gaussian-sampling-sdpi} (with $G$ in place of $\theta$) by applying the map $G\mapsto(\Phi(G_j))_{j\in[d]}$ to the parameter and the map $Y_{ij}\mapsto\one\{Y_{ij}\ge0\}$ to every observation. Therefore Theorem~\ref{thm:gaussian-sampling-sdpi} and Lemma~\ref{lem:sdpi-postprocessing} imply that $(\theta,S)$ satisfies an $\eta$-SDPI. As in the proof of Theorem~\ref{thm:gaussian-sampling-sdpi}, eq.~\eqref{eq:bernoulli-memorization} follows from Proposition~\ref{prop:sdpi-memorization}.
\end{proof}

We remark that the coefficient in Theorem~\ref{thm:probit-channel} need not be optimal for the Bernoulli observations, since thresholding discards information about the latent Gaussian observations.

\paragraph*{The information lower bound.} We use the probit-normal prior of scale $\sigma$ in each coordinate, with $\sigma$ a large multiple of $\alpha$. Under this prior most of the means are at distance of order $\sigma$ from $1/2$. Therefore an accurate estimate must recover most of the signs of the underlying Gaussian coordinates.

\begin{theorem}\label{thm:boolean-memorization}
Let $d,n\ge1$ and $0<\alpha\le1/240$, and let $\sigma=240\alpha$. Let $\bP$ be the average-case problem in which $\theta_j=\Phi(G_j)$ for independent $G_1,\ldots,G_d\sim N(0,\sigma^2)$ and $\mathcal P_\theta=\Ber(\theta_1)\otimes\cdots\otimes\Ber(\theta_d)$. Let $\mathcal A$ be an algorithm whose output $U=\mathcal A(S)\in\Re^d$ satisfies
\[
 \Pr\left[\frac1d\|U-\theta\|_1\le\alpha\right]\ge\frac{19}{20},
\]
where the probability is over the prior, the sample $S\sim\mathcal P_\theta^n$, and the randomness of $\mathcal A$. Then
\[
 I(U;\theta)\ge c_{\mathrm B}d,
\]
where $c_{\mathrm B}\dfn\log2-\hbin(3/10)>0$. In particular,
\[
 \mem_n(\mathcal A,\bP)\ge\frac{c_{\mathrm B}d}{240^2n\alpha^2}.
\]
\end{theorem}
\begin{proof}
We let $V_j=\one\{G_j\ge0\}$ and estimate it by $\widehat V_j=\one\{U_j\ge1/2\}$. The bits $V_1,\ldots,V_d$ are independent and uniform, and $V_j=\one\{\theta_j\ge1/2\}$. Therefore, if $\widehat V_j\ne V_j$ then $U_j$ and $\theta_j$ lie on different sides of $1/2$, and $|U_j-\theta_j|\ge|\theta_j-1/2|$.

Next we observe that $\Pr[|G_j|\le\sigma/4]=2\Phi(1/4)-1\le1/5$. In addition, $\sigma\le1$ and $\phi\ge\phi(1/4)>1/3$ on $[0,1/4]$, and therefore $\Phi(\sigma/4)-1/2\ge\sigma/12$. Thus every coordinate $j$ with $\widehat V_j\ne V_j$ and $|G_j|>\sigma/4$ contributes at least $\sigma/12$ to $\|U-\theta\|_1$. On the accuracy event there are at most $12\alpha d/\sigma$ such coordinates. Therefore the expected fraction of coordinates with $\widehat V_j\ne V_j$ is at most
\[
 \frac15+\frac{12\alpha}\sigma+\frac1{20}=\frac3{10},
\]
where the last term bounds the probability that the accuracy event fails.

By the binary case of Fano's inequality~\cite[Theorem~3.12]{PolyanskiyWu24-itbook}, $H(V_j\mid\widehat V_j)\le\hbin(\Pr[\widehat V_j\ne V_j])$ for every $j$. Using data processing and subadditivity of conditional entropy we get that
\begin{align*}
 I(U;\theta)\ge I(\widehat V;V)
 &=d\log2-H(V\mid\widehat V)\\
 &\ge d\log2-\sum_{j=1}^d\hbin(\Pr[\widehat V_j\ne V_j])\\
 &\ge d\log2-d\,\hbin(3/10),
\end{align*}
where the last inequality follows from concavity of $\hbin$ and its monotonicity on $[0,1/2]$. Substituting this bound and $\sigma=240\alpha$ into the memorization bound of Theorem~\ref{thm:probit-channel} (eq.~\eqref{eq:bernoulli-memorization}), we obtain the claimed lower bound on $\mem_n(\mathcal A,\bP)$.
\end{proof}

Proposition~\ref{prop:mean-memorization-upper} in Section~\ref{sec:mean-tightness} shows that Theorem~\ref{thm:boolean-memorization} is tight up to a constant factor whenever $n=\Omega(1/\alpha^2)$.

Our lower bounds for product Bernoulli means extend to algorithms with small expected error. By Markov's inequality, expected normalized error at most $\alpha/100$ implies normalized error at most $\alpha$ with probability at least $99/100$. Thus the lower bounds apply after rescaling $\alpha$ by a constant factor. Since $\Ex[d^{-1}\|U-\theta\|_1]\le(\Ex[d^{-1}\|U-\theta\|_2^2])^{1/2}$, Theorem~\ref{thm:boolean-memorization} also applies in the setting of~\cite[Theorem~3]{Livni23-information} (after mapping the coordinates from $\{\pm1\}$ to $\{0,1\}$). This improves the lower bound $\widetilde\Omega(d/(n\alpha^2)^5)$ proved there to $\Omega(d/(n\alpha^2))$.

\section{Selection}\label{sec:selection}

In this section we consider the problem of selecting $k$ out of $m$ coordinates whose means are all at least the $k$-th largest mean minus $\alpha$. We first show that the output of an accurate selection algorithm reveals $\Omega(k\log(m/k))$ nats about the means when each mean is drawn as $\Phi(G)$ for a Gaussian $G$ of suitable scale, that is, from the probit-normal prior of Section~\ref{sec:boolean-means} (with the scale chosen so that the upper tail of the prior contains the coordinates the algorithm must identify). We then use the SDPI for Bernoulli observations with a probit-normal prior (Theorem~\ref{thm:probit-channel}) to obtain excess memorization of $\Omega(k\log^2(m/k)/(n\alpha^2))$.

\paragraph*{The selection problem.}
For $\theta\in[0,1]^m$ we denote by $\theta_{(k)}$ its $k$-th largest coordinate. An algorithm solves the \emph{$(m,k)$-selection} (or top-$k$ selection) problem with accuracy $\alpha$ and failure probability $\beta$ on a family of distributions if it returns a set $T\subseteq[m]$ of size $k$ and, for every distribution in the family with mean $\theta$,
\begin{equation}\label{eq:selection-accuracy}
 \Pr\left[\min_{j\in T}\theta_j\ge\theta_{(k)}-\alpha\right]\ge1-\beta ,
\end{equation}
where the probability is over the sample and the randomness of the algorithm. Our lower bounds hold already for product Bernoulli distributions on $\{0,1\}^m$, where each record is a full vector of $m$ observations.

\subsection{Information needed to identify upper-tail coordinates}

We first show that a set that tends to contain elements from the beginning of a uniformly random ordering of $[m]$ must reveal information about the ordering. We state a version that allows some of the elements of the set to fall outside the beginning of the ordering.
\begin{lemma}\label{lem:ordering-information}
Let $\pi$ be a uniformly random permutation of $[m]$, and let $T$ be a $k$-element subset of $[m]$ jointly distributed with $\pi$. Let $t<m$, $1\le s\le\min\{k,t\}$ and $p\in[0,1]$. If
\[
 \Pr\bigl[|T\cap\{\pi(1),\ldots,\pi(t)\}|\ge s\bigr]\ge p ,
\]
then
\[
 I(T;\pi)\ge p\left[s\log\frac mt-\log\binom ks\right]-\log2 .
\]
In particular, if $T\subseteq\{\pi(1),\ldots,\pi(t)\}$ with probability at least $p$, then $I(T;\pi)\ge pk\log(m/t)-\log2$.
\end{lemma}
\begin{proof}
As in the proof of Theorem~\ref{thm:gaussian-memorization}, we compare the joint distribution of $(\pi,T)$ with the product of its marginals, under which $\pi$ is uniform and independent of $T$. Under the product distribution, a fixed $s$-element subset of $[m]$ lies in $\{\pi(1),\ldots,\pi(t)\}$ with probability
\[
 \frac{\binom ts}{\binom ms}=\prod_{i=0}^{s-1}\frac{t-i}{m-i}\le\left(\frac tm\right)^s .
\]
By the union bound over the $\binom ks$ subsets of $T$ of size $s$, the event $E=\{|T\cap\{\pi(1),\ldots,\pi(t)\}|\ge s\}$ has probability at most $q\dfn\binom ks(t/m)^s$ under the product distribution. Note that $s\log(m/t)-\log\binom ks=\log(1/q)$ and therefore the claimed lower bound is negative if $q\ge1$.

If $q<1$, we denote by $p'\ge p$ and $q'\le q$ the probabilities of $E$ under the joint and the product distributions. By data processing for relative entropy applied to the indicator of $E$, we have that
\[
 I(T;\pi)\ge\KL\bigl(\Ber(p')\Vert\Ber(q')\bigr)\ge p'\log\frac1{q'}-\hbin(p')\ge p\log\frac1q-\log2 ,
\]
where the second inequality drops the nonnegative term $(1-p')\log(1/(1-q'))$ and the third uses $p'\ge p$, $q'\le q<1$ and $\hbin\le\log2$.
\end{proof}

We now apply Lemma~\ref{lem:ordering-information} to the ordering of the coordinates by their means. We choose the scale of the probit-normal prior so that, with high probability, the coordinates whose means are at least the $k$-th largest mean minus $\alpha$ lie in the upper tail of the prior. This choice gives a factor $\log(m/k)$ both in the information about the means and in the coefficient $1/(n\sigma^2)$ of the memorization bound~\eqref{eq:bernoulli-memorization}.

\begin{theorem}\label{thm:selection-memorization}
Let $m,k,n$ be positive integers with $m/k\ge e^{64}$, let $0<\alpha\le1/16$, and set
\[
 \sigma=\frac{8\alpha}{\sqrt{\log(m/k)}} .
\]
Let $\theta$ be drawn from the product probit-normal prior of scale $\sigma$ on $[0,1]^m$. Conditional on $\theta$, let $S$ consist of $n$ independent samples from the product Bernoulli distribution with mean $\theta$, and let $\bP$ denote the resulting average-case problem. If an algorithm $\mathcal A$ returns a $k$-element set and
\[
 \Pr\left[\min_{j\in\mathcal A(S)}\theta_j\ge\theta_{(k)}-\alpha\right]\ge\frac{19}{20} ,
\]
where the probability is over $\theta$, $S$ and the randomness of $\mathcal A$, then
\begin{equation}\label{eq:selection-useful-information}
 I(\mathcal A(S);\theta)\ge\frac{k\log(m/k)}{32}.
\end{equation}
In particular,
\begin{equation}\label{eq:selection-memorization}
 \mem_n(\mathcal A,\bP)\ge\frac{k\log^2(m/k)}{2048\,n\alpha^2}.
\end{equation}
\end{theorem}
\begin{proof}
We use a higher and a lower threshold on the means. With probability at least $93/100$, at least $k$ means exceed the higher threshold, at most $t$ means exceed the lower one, and the output is accurate. On this event every selected coordinate exceeds the lower threshold, and therefore the output lies among the $t$ coordinates with the largest means, which allows us to apply Lemma~\ref{lem:ordering-information}.

We write $\ell=\log(m/k)\ge64$ and generate $\theta$ as $\theta_j=\Phi(\sigma g_j)$ for independent standard Gaussians $g_1,\ldots,g_m$. We use the thresholds
\[
 u=\Phi(8\alpha),\qquad v=\Phi(4\alpha),
 \qquad t=\lfloor m e^{-\ell/16}\rfloor .
\]
By our choice of $\sigma$, $\theta_j\ge u$ if and only if $g_j\ge\sqrt\ell$, and $\theta_j\ge v$ if and only if $g_j\ge\sqrt\ell/2$. We also have that $u-v\ge4\alpha\,\phi(8\alpha)\ge4\alpha\,\phi(1/2)>\alpha$, since $8\alpha\le1/2$.

By the Gaussian tail bounds $\frac{x}{1+x^2}\phi(x)\le\Pr[g_j\ge x]\le\frac{\phi(x)}x$ for $x>0$ \cite[Exercise~V.25, eq.~(V.8)]{PolyanskiyWu24-itbook}, applied with $x=\sqrt\ell$ for the lower bound and with $x=\sqrt\ell/2$ for the upper bound, we have that
\begin{align*}
 \Pr[\theta_j\ge u]
 &=\Pr[g_j\ge\sqrt\ell]
 \ge\frac{e^{-\ell/2}}{2\sqrt{2\pi\ell}}
 \ge16e^{-\ell},\\
 \Pr[\theta_j\ge v]
 &=\Pr[g_j\ge\sqrt\ell/2]
 \le\frac{2e^{-\ell/8}}{\sqrt{2\pi\ell}}
 \le\frac12 e^{-\ell/8},
\end{align*}
where we used that $x/(1+x^2)\ge1/(2x)$ for $x\ge1$, and that $e^{\ell/2}\ge32\sqrt{2\pi\ell}$ and $\sqrt{2\pi\ell}\ge4$ for $\ell\ge64$.

We denote by $N_u$ and $N_v$ the numbers of coordinates $j$ with $\theta_j\ge u$ and $\theta_j\ge v$, respectively. The count $N_u$ is binomial with mean $\mu\ge16me^{-\ell}=16k$. By the multiplicative Chernoff bound, $\Pr[N_u<k]\le\exp(-(\mu-k)^2/(2\mu))$, and the right-hand side is decreasing in $\mu$ for $\mu\ge k$. Therefore
\[
 \Pr[N_u<k]\le e^{-225k/32}<\frac1{100} .
\]
At the same time, $\Ex[N_v]\le\frac m2e^{-\ell/8}$ and therefore, by Markov's inequality, $N_v\le50me^{-\ell/8}$ with probability at least $99/100$. Since $50e^{-\ell/8}\le e^{-\ell/16}$ for $\ell\ge64$ and $N_v$ is an integer, $N_v\le t$ on this event. We also note that $me^{-\ell/16}=ke^{15\ell/16}\ge ke^{60}$ and thus $k\le t<m$.

We denote by $\pi$ the permutation that orders the coordinates by decreasing mean, so that $\theta_{\pi(1)}>\cdots>\theta_{\pi(m)}$. The coordinates of $\theta$ are i.i.d.\ with a continuous distribution. Therefore ties have probability zero and $\pi$ is uniformly distributed. Now suppose that $N_u\ge k$, $N_v\le t$ and $\min_{j\in\mathcal A(S)}\theta_j\ge\theta_{(k)}-\alpha$. Then $\theta_{(k)}\ge u$, and therefore every $j\in\mathcal A(S)$ satisfies $\theta_j\ge u-\alpha>v$. Since the coordinates with mean at least $v$ are $\pi(1),\ldots,\pi(N_v)$, we get that $\mathcal A(S)\subseteq\{\pi(1),\ldots,\pi(t)\}$. By the union bound, this happens with probability at least $1-1/20-2/100=93/100$.

By data processing (since $\pi$ is a function of $\theta$) and Lemma~\ref{lem:ordering-information} with $s=k$ and $p=93/100$, we obtain that
\begin{align*}
 I(\mathcal A(S);\theta)
 &\ge I(\mathcal A(S);\pi)\\
 &\ge\frac{93}{100}k\log\frac mt-\log2\\
 &\ge\frac{93}{1600}k\ell-\log2\\
 &\ge\frac{k\ell}{32},
\end{align*}
where we used that $\log(m/t)\ge\ell/16$ and that $\frac{43}{1600}k\ell\ge\frac{43\cdot64}{1600}>\log2$, giving~\eqref{eq:selection-useful-information}.

By the memorization bound of Theorem~\ref{thm:probit-channel} (eq.~\eqref{eq:bernoulli-memorization}) with $\sigma^2=64\alpha^2/\ell$, we have that
\[
 \mem_n(\mathcal A,\bP)\ge\frac{I(\mathcal A(S);\theta)}{n\sigma^2}\ge\frac{k\ell}{32}\cdot\frac{\ell}{64\,n\alpha^2}=\frac{k\ell^2}{2048\,n\alpha^2} .
\]
\end{proof}

Section~\ref{sec:selection-tightness} shows that the memorization lower bound of Theorem~\ref{thm:selection-memorization} is tight up to a constant factor when $k\le m^{1-c}$ (for a constant $c>0$) and $n=\Omega(\log(m)/\alpha^2)$.

For $k=1$, Theorem~\ref{thm:selection-memorization} also gives a memorization lower bound for proper agnostic learning. Consider the class of the $m$ coordinate functions $h_j(x)=x_j$ on $\{0,1\}^m$ and labeled examples $(x,1)$, where $x$ is drawn from the product Bernoulli distribution with mean $\theta$. The error of $h_j$ is $1-\theta_j$, and therefore a proper agnostic learner with excess error at most $\alpha$ outputs a coordinate $j$ with $\theta_j\ge\theta_{(1)}-\alpha$. Since the map $x\mapsto(x,1)$ is one-to-one, the excess memorization of the learner is equal to that of the resulting selection algorithm. Thus, under the conditions of Theorem~\ref{thm:selection-memorization} with $k=1$, every proper agnostic learner for this class has excess memorization $\Omega(\log^2m/(n\alpha^2))$.

\section{Rank-one Gaussian principal component analysis}\label{sec:pca}

In this section we prove a memorization lower bound for rank-one Gaussian principal component analysis (PCA) in the spiked covariance model. Specifically, we show that an algorithm whose output direction fails to capture at most $\alpha$ of the variance must have excess memorization $\Omega(d^2/(n\gamma\alpha))$, where $\gamma\in(0,1]$ is the spike and $\alpha$ is at most a small constant times $\gamma$. Unlike in mean estimation, the unknown parameter enters through the covariance of the observations rather than their mean, so the Gaussian channel SDPI of Section~\ref{sec:means} does not apply. Instead, we prove an approximate SDPI under a Gaussian prior via the Gaussian log-Sobolev inequality and a truncation of the sample score, and combine it with sign recovery for the coordinates of the parameter.

We consider the family
\[
 \mathcal P_v=N(0,\Sigma_v),\qquad
 \Sigma_v=I_d+\gamma vv^\top,\qquad v\in\mathbb S^{d-1},
\]
where $d\ge2$ and the spike $\gamma\in(0,1]$ is known to the algorithm. Thus the population eigenvalues are $1+\gamma,1,\ldots,1$ and $v$ is the principal direction. An algorithm receives $n$ independent observations from $\mathcal P_v$ and outputs a rank-one orthogonal projector $\widehat\Pi$. We denote by $\lambda_1(\Sigma)$ the largest eigenvalue of a symmetric matrix $\Sigma$, and we measure the loss of $\widehat\Pi$ by the variance that it fails to capture:
\begin{equation}\label{eq:pca-loss}
 L_v(\widehat\Pi)\dfn\lambda_1(\Sigma_v)-\operatorname{tr}(\Sigma_v\widehat\Pi)
 =\gamma\bigl(1-v^\top\widehat\Pi v\bigr)
 =\frac\gamma2\|\widehat\Pi-vv^\top\|_{\mathrm F}^2 .
\end{equation}
Note that $\mathcal P_v=\mathcal P_{-v}$ and $L_v=L_{-v}$, since both depend on $v$ only through $vv^\top$. Throughout this section we write $p\dfn d-1$, and we parameterize unit vectors in the upper hemisphere of $\mathbb S^{d-1}$ by unconstrained coordinates $\theta\in\Re^p$:
\[
 v_\theta\dfn\frac{(1,\theta)}{\sqrt{1+\|\theta\|_2^2}}\in\mathbb S^{d-1},\qquad
 \Pi_\theta\dfn v_\theta v_\theta^\top .
\]
The map $\theta\mapsto v_\theta$ is smooth and injective, since $v_{\theta,1}=(1+\|\theta\|_2^2)^{-1/2}>0$ and $\theta_j=v_{\theta,j+1}/v_{\theta,1}$ for every $j\in[p]$. Moreover, the off-diagonal entries in the first row of $\Pi_\theta$ are $(\Pi_\theta)_{1,j+1}=\theta_j/(1+\|\theta\|_2^2)$.

\subsection{An approximate SDPI for the spiked model}\label{sec:pca-sdpi}

Under the prior $\theta\sim N(0,\sigma^2I_p)$, we bound $I(U;\theta)$ in two steps, both using the gradient of the sample log-density with respect to $\theta$ (the \emph{score} of the sample). First, the Gaussian log-Sobolev inequality bounds $I(U;\theta)$ by a multiple of the second moment of the conditional mean of the score given $(\theta,U)$. Second, the Donsker--Varadhan variational formula bounds this conditional mean in terms of $I(U;S\mid\theta)$ when the linear projections of the score are sub-Gaussian. This condition fails, since each term of the score is the product of two independent Gaussian projections of an observation. To get around this, we split each observation into its component along $v_\theta$ and an independent orthogonal component. Given the components along $v_\theta$, the score is centered Gaussian with covariance proportional to the sum of their squares. We therefore apply the Donsker--Varadhan formula to the score restricted to the event that this sum is at most a constant multiple of $n$, and bound the contribution of the complementary event by its second moment.

We begin by deriving this conditional Gaussian representation of the sample score.

\begin{lemma}\label{lem:pca-score}
Let $d\ge2$, $p=d-1$, $0<\gamma\le1$, $\theta\in\Re^p$, and $n\ge1$. Let $S=(X_1,\ldots,X_n)\sim\mathcal P_{v_\theta}^n$, and let $Z_\theta(S)\dfn\nabla_\theta\log q_\theta^{(n)}(S)$ be its score, where $q_\theta^{(n)}$ is the density of $\mathcal P_{v_\theta}^n$. Let $J_\theta\in\Re^{d\times p}$ be the Jacobian matrix of $\theta\mapsto v_\theta$, and set
\[
 \kappa\dfn\frac{\gamma^2}{1+\gamma}
 \qquad\text{and}\qquad
 R_\theta(S)\dfn\frac1{1+\gamma}\sum_{i=1}^n(v_\theta^\top X_i)^2.
\]
Then $R_\theta(S)\sim\chi_n^2$, $\|J_\theta\|_{\mathrm{op}}\le1$, and
\begin{equation}\label{eq:pca-score-conditional}
 Z_\theta(S)\mid R_\theta(S)
 \sim N\bigl(0,\kappa R_\theta(S)J_\theta^\top J_\theta\bigr).
\end{equation}
In particular, $\Ex[Z_\theta(S)]=0$ and $\Ex[Z_\theta(S)Z_\theta(S)^\top]=n\kappa J_\theta^\top J_\theta\preceq n\kappa I_p$. Moreover, $\|Z_\theta(s)\|_2\le\sum_{i=1}^n\|x_i\|_2^2$ for every $s=(x_1,\ldots,x_n)\in(\Re^d)^n$.
\end{lemma}
\begin{proof}
Since $\Sigma_{v_\theta}=I_d+\gamma\Pi_\theta$ has determinant $1+\gamma$ and inverse $I_d-\gamma\Pi_\theta/(1+\gamma)$, the density $q_\theta$ of a single observation satisfies
\[
 \log q_\theta(x)=-\frac d2\log(2\pi)-\frac12\log(1+\gamma)
 -\frac12\|x\|_2^2+\frac\gamma{2(1+\gamma)}(v_\theta^\top x)^2.
\]
Differentiating $v_\theta$ in direction $u\in\Re^p$ gives
\[
 J_\theta u=\frac1{\sqrt{1+\|\theta\|_2^2}}
 (I_d-v_\theta v_\theta^\top)\begin{pmatrix}0\\u\end{pmatrix},
\]
so $v_\theta^\top J_\theta=0$ and $\|J_\theta\|_{\mathrm{op}}\le1$ (since $I_d-v_\theta v_\theta^\top$ is the orthogonal projector onto $v_\theta^\perp$). By the chain rule, for every $s=(x_1,\ldots,x_n)\in(\Re^d)^n$,
\[
 Z_\theta(s)=\frac\gamma{1+\gamma}\sum_{i=1}^n
 (v_\theta^\top x_i)J_\theta^\top x_i,
\]
and therefore $\|Z_\theta(s)\|_2\le\sum_{i=1}^n|v_\theta^\top x_i|\,\|J_\theta^\top x_i\|_2\le\sum_{i=1}^n\|x_i\|_2^2$.

Since $\Sigma_{v_\theta}=(1+\gamma)v_\theta v_\theta^\top+(I_d-v_\theta v_\theta^\top)$, we can decompose each observation as $X_i=\sqrt{1+\gamma}\,G_iv_\theta+H_i$, where $G_1,\ldots,G_n\sim N(0,1)$ and $H_1,\ldots,H_n\sim N(0,I_d-v_\theta v_\theta^\top)$ are mutually independent. Because $v_\theta^\top H_i=0$ almost surely and $v_\theta^\top J_\theta=0$, we have $v_\theta^\top X_i=\sqrt{1+\gamma}\,G_i$ and $J_\theta^\top X_i=J_\theta^\top H_i\sim N(0,J_\theta^\top J_\theta)$. Thus $R_\theta(S)=\sum_{i=1}^nG_i^2\sim\chi_n^2$ and $Z_\theta(S)=\sqrt\kappa\sum_{i=1}^nG_iJ_\theta^\top H_i$. Conditional on $(G_1,\ldots,G_n)$, $Z_\theta(S)$ is centered Gaussian with covariance $\kappa(\sum_{i=1}^nG_i^2)J_\theta^\top J_\theta=\kappa R_\theta(S)J_\theta^\top J_\theta$, which depends on $(G_1,\ldots,G_n)$ only through $R_\theta(S)$. This establishes eq.~\eqref{eq:pca-score-conditional}, and averaging over $R_\theta(S)$ (using $\Ex[R_\theta(S)]=n$) together with $\|J_\theta\|_{\mathrm{op}}\le1$ gives $\Ex[Z_\theta(S)]=0$ and $\Ex[Z_\theta(S)Z_\theta(S)^\top]=n\kappa J_\theta^\top J_\theta\preceq n\kappa I_p$.
\end{proof}

We now combine Lemma~\ref{lem:pca-score} with the Gaussian log-Sobolev inequality and the Donsker--Varadhan variational formula to obtain two upper bounds on $I(U;\theta)$: an unconditional capacity bound (which yields the nonprivate sample complexity) and an approximate SDPI in terms of $I(U;S\mid\theta)$.
\begin{lemma}\label{lem:pca-sdpi}
Let $d\ge2$, $p=d-1$, $0<\gamma\le1$, $\sigma>0$, and $n\ge1$. Let $\theta\sim N(0,\sigma^2I_p)$ and, conditional on $\theta$, let $S\sim\mathcal P_{v_\theta}^n$. Setting $\kappa\dfn\gamma^2/(1+\gamma)$, every Markov chain $\theta\to S\to U$ satisfies $I(U;\theta)\le\frac12n\kappa\sigma^2p$ and
\begin{equation}\label{eq:pca-sdpi}
 I(U;\theta)\le8\kappa\sigma^2n\,I(U;S\mid\theta)+2\kappa\sigma^2p.
\end{equation}
\end{lemma}
\begin{proof}
We first assume that $U$ has finite range. For each output value $u$ with $\Pr[U=u]>0$, let $g_u(\theta)\dfn\Pr[U=u\mid\theta]=\int\Pr[U=u\mid S=s]\,q_\theta^{(n)}(s)\,\mathrm ds$. Since the Gaussian density $q_\theta^{(n)}$ is positive everywhere, $g_u(\theta)>0$ for every $\theta\in\Re^p$. Moreover, $I_d\preceq\Sigma_{v_\theta}\preceq2I_d$ implies $q_\theta^{(n)}(s)\le(2\pi)^{-nd/2}\exp(-\frac14\sum_{i=1}^n\|x_i\|_2^2)$, and Lemma~\ref{lem:pca-score} gives $\|Z_\theta(s)\|_2\le\sum_{i=1}^n\|x_i\|_2^2$. Dominated convergence therefore allows us to differentiate $g_u$ under the integral sign, giving
\[
 \nabla\log g_u(\theta)
 =\frac{\int\Pr[U=u\mid S=s]\,q_\theta^{(n)}(s)Z_\theta(s)\,\mathrm ds}{g_u(\theta)}
 =\Ex[Z_\theta(S)\mid\theta,U=u].
\]

For $G\sim N(0,I_p)$ and continuously differentiable $F\colon\Re^p\to\Re$ with $\Ex[F(G)^2]=1$ and $\Ex\|\nabla F(G)\|_2^2<\infty$, the Gaussian log-Sobolev inequality~\cite{Gross75-lsi} (see~\cite[Exercise~I.65(d)]{PolyanskiyWu24-itbook}) states that $\Ex[F(G)^2\log F(G)^2]\le2\,\Ex\|\nabla F(G)\|_2^2$. For each $u$ with $\Pr[U=u]>0$, let $f_u(\theta)\dfn g_u(\theta)/\Pr[U=u]$ be the density of $P_{\theta\mid U=u}$ with respect to $P_\theta$, and set $F_u(z)\dfn\sqrt{f_u(\sigma z)}$. Then $\Ex[F_u(G)^2]=1$ and $\nabla F_u(z)=\frac\sigma2\sqrt{f_u(\sigma z)}\,\nabla\log g_u(\sigma z)$. Since $\theta=\sigma G$ has distribution $P_\theta$, averaging over $U$ and applying Jensen's inequality and Lemma~\ref{lem:pca-score} yields
\[
 \sum_{u:\,\Pr[U=u]>0}\Pr[U=u]\,\Ex\|\nabla F_u(G)\|_2^2
 =\frac{\sigma^2}{4}\Ex\bigl[\|\Ex[Z_\theta(S)\mid\theta,U]\|_2^2\bigr]
 \le\frac{\sigma^2}{4}\Ex\|Z_\theta(S)\|_2^2
 \le\frac{n\kappa\sigma^2p}{4}<\infty.
\]
In particular, $\Ex\|\nabla F_u(G)\|_2^2<\infty$ whenever $\Pr[U=u]>0$. Applying the Gaussian log-Sobolev inequality to each $F_u$ and averaging over $U$ gives
\begin{equation}\label{eq:pca-score-information}
 I(U;\theta)
 =\Ex_U[\KL(P_{\theta\mid U}\Vert P_\theta)]
 \le\frac{\sigma^2}{2}\Ex\bigl[\|\Ex[Z_\theta(S)\mid\theta,U]\|_2^2\bigr]
 \le\frac12n\kappa\sigma^2p,
\end{equation}
which establishes the first bound.

To prove eq.~\eqref{eq:pca-sdpi}, fix $\theta$ and decompose the score as $Z_\theta(S)=Z_0+Z_1$, where $Z_0\dfn Z_\theta(S)\one\{R_\theta(S)\le4n\}$ and $Z_1\dfn Z_\theta(S)\one\{R_\theta(S)>4n\}$. By eq.~\eqref{eq:pca-score-conditional} and $\|J_\theta\|_{\mathrm{op}}\le1$, for every vector $w\in\Re^p$, conditional on $(\theta,R_\theta(S))$ the variable $\langle w,Z_0\rangle$ equals $0$ if $R_\theta(S)>4n$ and is otherwise centered Gaussian with variance $\kappa R_\theta(S)\|J_\theta w\|_2^2\le4\kappa n\|w\|_2^2$. Taking expectations over $R_\theta(S)$ gives
\begin{equation}\label{eq:pca-truncated-score}
 \log\Ex[e^{\langle w,Z_0\rangle}\mid\theta]\le2\kappa n\|w\|_2^2
 \qquad\text{for every }w\in\Re^p.
\end{equation}
For the tail $Z_1$, let $R\dfn R_\theta(S)\sim\chi_n^2$. Differentiating its moment generating function $\Ex[e^{sR}]=(1-2s)^{-n/2}$ at $s=1/4$ gives $\Ex[Re^{R/4}]=2n\cdot2^{n/2}$, and hence
\[
 \Ex[R\one\{R>4n\}]
 \le e^{-n}\Ex[Re^{R/4}]
 =2n\exp\bigl(-(1-\tfrac12\log2)n\bigr)
 <2ne^{-n/2}<2,
\]
where the last two inequalities use $1-\frac12\log2>\frac12$ and $e^{n/2}\ge1+\frac n2+\frac{n^2}8>n$. By eq.~\eqref{eq:pca-score-conditional} and $\|J_\theta\|_{\mathrm{op}}\le1$, it follows that $\Ex[\|Z_1\|_2^2\mid\theta]=\kappa\operatorname{tr}(J_\theta^\top J_\theta)\Ex[R\one\{R>4n\}]\le2\kappa p$.

Next, for each $(\theta,u)$ with $\Pr[U=u]>0$, set $D_{\theta,u}\dfn\KL(P_{S\mid\theta,U=u}\Vert\mathcal P_{v_\theta}^n)$ and $b_{\theta,u}\dfn\Ex[Z_0\mid\theta,U=u]$. Applying the Donsker--Varadhan variational formula~\cite[Theorem~4.6]{PolyanskiyWu24-itbook} to $\langle w,Z_0\rangle$ with $w=b_{\theta,u}/(4\kappa n)$, together with eq.~\eqref{eq:pca-truncated-score}, gives
\[
 \frac{\|b_{\theta,u}\|_2^2}{4\kappa n}
 =\Ex[\langle w,Z_0\rangle\mid\theta,U=u]
 \le D_{\theta,u}+2\kappa n\|w\|_2^2
 =D_{\theta,u}+\frac{\|b_{\theta,u}\|_2^2}{8\kappa n},
\]
and hence $\|b_{\theta,u}\|_2^2\le8\kappa nD_{\theta,u}$. Using $\|x+y\|_2^2\le2\|x\|_2^2+2\|y\|_2^2$ in eq.~\eqref{eq:pca-score-information}, applying this bound to $Z_0$ and Jensen's inequality to $Z_1$, and noting that $\Ex[D_{\theta,U}]=I(U;S\mid\theta)$, we obtain
\begin{align*}
 I(U;\theta)
 &\le\sigma^2\Ex\bigl[\|\Ex[Z_0\mid\theta,U]\|_2^2\bigr]
      +\sigma^2\Ex\bigl[\|\Ex[Z_1\mid\theta,U]\|_2^2\bigr]\\
 &\le8\kappa\sigma^2n\,\Ex[D_{\theta,U}]+\sigma^2\Ex\|Z_1\|_2^2
 \le8\kappa\sigma^2n\,I(U;S\mid\theta)+2\kappa\sigma^2p.
\end{align*}
Finally, for general $U$, both bounds follow by applying the finite-range case to finite quantizations of $U$, using data processing for $I(\cdot;S\mid\theta)$ and the characterization of mutual information as a supremum over finite partitions~\cite[eq.~(4.29)]{PolyanskiyWu24-itbook}.
\end{proof}

Since $\theta\to S\to U$ is a Markov chain, $I(U;S)=I(U;\theta)+I(U;S\mid\theta)$, so eq.~\eqref{eq:pca-sdpi} can be written as the approximate SDPI
\[
 I(U;\theta)\le\frac K{1+K}\,I(U;S)+\frac{2\kappa\sigma^2p}{1+K},
 \qquad K\dfn8\kappa\sigma^2n,
\]
with contraction coefficient $1-\Theta(1/(n\gamma^2\sigma^2))$ up to the additive $O(\gamma^2\sigma^2p)$ term.

\subsection{Memorization lower bound}\label{sec:pca-lower}

We now choose the prior scale $\sigma$ proportional to $\sqrt{\alpha/(\gamma d)}$, so that each coordinate of $\theta$ typically has magnitude of order $\sqrt{\alpha/(\gamma d)}$. Since the off-diagonal entries in the first row of $\Pi_\theta$ have the signs of the coordinates of $\theta$, a projector $\widehat\Pi$ with loss at most $\alpha$ recovers the signs of most coordinates of $\theta$ through the signs of the corresponding entries of $\widehat\Pi$. These $d-1$ signs are independent uniform bits, so the output carries $\Omega(d)$ information about $\theta$, and Lemma~\ref{lem:pca-sdpi} yields the memorization lower bound.
\begin{theorem}\label{thm:pca-memorization}
There are absolute constants $c_0,c_1>0$ such that, for every $d\ge2$, $0<\gamma\le1$, and $0<\alpha\le c_0\gamma$, there is a prior $\Psi$ on $\mathbb S^{d-1}$ such that the average-case problem $\bP=(\mathcal P_v)_{v\sim\Psi}$ has the following property. If an algorithm $\mathcal A$ uses $n$ samples, outputs a rank-one orthogonal projector $\widehat\Pi=\mathcal A(S)$, and satisfies
\[
 \Pr_{v\sim\Psi,\,S\sim\mathcal P_v^n,\,\mathcal A}[L_v(\widehat\Pi)\le\alpha]\ge\frac34,
\]
then
\[
 n\ge c_1\frac d{\gamma\alpha}
 \qquad\text{and}\qquad
 \mem_n(\mathcal A,\bP)\ge c_1\frac{d^2}{n\gamma\alpha} .
\]
Furthermore, there is a deterministic function $U$ of $\widehat\Pi$ that takes at most $2^{d-1}$ values and satisfies $I(U;S\mid v)\ge c_1d^2/(n\gamma\alpha)$.
\end{theorem}
\begin{proof}
Let $\tilde\alpha\dfn\sqrt{\alpha/\gamma}$, so that $L_v(\widehat\Pi)\le\alpha$ is equivalent to $\|\widehat\Pi-\Pi_\theta\|_{\mathrm F}^2\le2\tilde\alpha^2$ by eq.~\eqref{eq:pca-loss}. Set $\sigma\dfn100\tilde\alpha/\sqrt p$ and $c_0\dfn10^{-6}$, so that $p\sigma^2=10^4\alpha/\gamma\le1/100$. Let $\Psi$ be the distribution of $v_\theta$ for $\theta\sim N(0,\sigma^2I_p)$. Since $\theta\mapsto v_\theta$ is injective, conditioning on $v$ is equivalent to conditioning on $\theta$.

Define the coordinate signs $V_j\dfn\one\{\theta_j\ge0\}$ and the deterministic post-processing $U=(U_1,\ldots,U_p)\in\{0,1\}^p$ of $\widehat\Pi$ by $U_j\dfn\one\{\widehat\Pi_{1,j+1}\ge0\}$ for $j\in[p]$, which takes at most $2^p=2^{d-1}$ values. Consider the event $E\dfn\{L_v(\widehat\Pi)\le\alpha,\,\|\theta\|_2\le1\}$. By the accuracy assumption and Markov's inequality applied to $\|\theta\|_2^2$,
\[
 \Pr[E^c]
 \le\Pr[L_v(\widehat\Pi)>\alpha]+\Pr[\|\theta\|_2^2>1]
 \le\frac14+p\sigma^2
 \le\frac{26}{100}.
\]
Recall that $(\Pi_\theta)_{1,j+1}=\theta_j/(1+\|\theta\|_2^2)$. Whenever $U_j\ne V_j$, the entries $\widehat\Pi_{1,j+1}$ and $(\Pi_\theta)_{1,j+1}$ lie on opposite sides of $0$, so $|(\Pi_\theta)_{1,j+1}|\le|(\widehat\Pi-\Pi_\theta)_{1,j+1}|$. On $E$, we also have $1+\|\theta\|_2^2\le2$, so $|\theta_j|\le2|(\widehat\Pi-\Pi_\theta)_{1,j+1}|$. Because both $\widehat\Pi$ and $\Pi_\theta$ are symmetric, the off-diagonal entries in the first row and first column contribute twice to the squared Frobenius norm, giving
\begin{equation}\label{eq:pca-sign-error}
 \sum_{j:\,U_j\ne V_j}\theta_j^2
 \le4\sum_{j=1}^p\bigl(\widehat\Pi_{1,j+1}-(\Pi_\theta)_{1,j+1}\bigr)^2
 \le2\|\widehat\Pi-\Pi_\theta\|_{\mathrm F}^2
 \le4\tilde\alpha^2.
\end{equation}
On $E$, each coordinate with $U_j\ne V_j$ and $|\theta_j|>\sigma/10$ contributes more than $\sigma^2/100=100\tilde\alpha^2/p$ to the left-hand side of eq.~\eqref{eq:pca-sign-error}, so there are at most $\frac4{100}p$ such coordinates. In addition, since $\theta_j/\sigma\sim N(0,1)$ has density at most $1/\sqrt{2\pi}$, we have $\Pr[|\theta_j|\le\sigma/10]\le1/(5\sqrt{2\pi})<8/100$ for every $j\in[p]$. If $U_j\ne V_j$, then either $E$ fails, or $|\theta_j|\le\sigma/10$, or both $E$ and $|\theta_j|>\sigma/10$ hold. Averaging over $j\in[p]$ yields
\[
 \frac1p\sum_{j=1}^p\Pr[U_j\ne V_j]
 \le\frac{26}{100}+\frac8{100}+\frac4{100}
 =\frac{38}{100}<\frac25.
\]
Because $V_1,\ldots,V_p$ are independent $\Ber(1/2)$ bits, the binary Fano inequality and concavity and monotonicity of $\hbin$ on $[0,1/2]$ (as in the proof of Theorem~\ref{thm:boolean-memorization}), together with Pinsker's inequality $\log2-\hbin(2/5)\ge2(2/5-1/2)^2=1/50$, give
\begin{equation}\label{eq:pca-useful-information}
 I(U;\theta)\ge I(U;V)
 \ge p\bigl(\log2-\hbin(2/5)\bigr)
 \ge\frac p{50}.
\end{equation}

We now apply Lemma~\ref{lem:pca-sdpi}. Combining eq.~\eqref{eq:pca-useful-information} with its first bound and $\kappa=\gamma^2/(1+\gamma)\le\gamma^2$ gives
\[
 \frac p{50}\le I(U;\theta)
 \le\frac12n\kappa\sigma^2p\le5000\,n\gamma\alpha,
\]
and hence $n\ge p/(250000\,\gamma\alpha)\ge d/(500000\,\gamma\alpha)$ since $p=d-1\ge d/2$. Next, since $\gamma\le1$ implies $\kappa\le1/2$, we have $2\kappa\sigma^2p\le p\sigma^2\le1/100$. Substituting eq.~\eqref{eq:pca-useful-information} into eq.~\eqref{eq:pca-sdpi} of Lemma~\ref{lem:pca-sdpi} therefore gives
\[
 \frac p{100}\le\frac p{50}-\frac1{100}
 \le8\kappa\sigma^2n\,I(U;S\mid\theta),
\]
where the first inequality uses $p\ge1$. Using $\kappa\sigma^2\le10^4\gamma\alpha/p$ and $p\ge d/2$, we conclude that
\[
 I(U;S\mid v)=I(U;S\mid\theta)
 \ge\frac p{800\kappa\sigma^2n}
 \ge\frac{p^2}{8\cdot10^6\,n\gamma\alpha}
 \ge\frac{d^2}{32\cdot10^6\,n\gamma\alpha}.
\]
By data processing, $\mem_n(\mathcal A,\bP)=I(\widehat\Pi;S\mid v)\ge I(U;S\mid v)$, so all claims hold with $c_1=1/(32\cdot10^6)$.
\end{proof}

Proposition~\ref{prop:pca-memorization-upper} in Section~\ref{sec:pca-tightness} shows that the memorization lower bound of Theorem~\ref{thm:pca-memorization} is tight up to a constant factor whenever $n=\Omega(d/(\gamma\alpha))$.

\section{Information upper bounds from privacy and replicability}\label{sec:conversions}

In this section we prove the \emph{upper} bounds on excess memorization for private and replicable algorithms. These upper bounds can be combined with our memorization lower bounds to yield sample complexity lower bounds for private and replicable algorithms. We first show that an $(\eps,\delta)$-differentially private algorithm run on $n$ independent records from a discrete distribution $\mathcal D$ reveals at most $n[\eps^2/2+\delta(H(\mathcal D)+3)]$ nats about its input when $\eps\le1$. No bound of this form holds for continuous records. For them we prove a bound for algorithms with at most $M$ possible outputs, in which $\log M$ takes the place of $H(\mathcal D)$. We then show that a $\rho$-replicable algorithm can be converted into an algorithm whose output reveals at most $\min\{3/e,\,2\rho+\rho\log(1/\rho)\}$ nats about its sample, at the cost of doubling the sample size and losing at most $\rho$ in the success probability.

\subsection{Approximate differential privacy}\label{sec:privacy-information}

We use replacement adjacency throughout, that is, two datasets are adjacent if they have the same size and differ in one record. For $\eps\ge0$ and $\delta\in[0,1]$, an algorithm $\mathcal A$ is $(\eps,\delta)$-differentially private if for every pair of adjacent datasets $s,s'$ and every set of outputs $E$,
\[
    \Pr[\mathcal A(s)\in E]\le e^\eps\Pr[\mathcal A(s')\in E]+\delta .
\]

We first bound the information that a private algorithm reveals about independent records from a discrete distribution $\mathcal D$ in terms of the entropy of a single record. As noted in~\cite[Section~1.3]{FeldmanKL25-memorization}, known results imply the bound $I(\mathcal A(S);S)=O(\eps^2n+\delta n(H(\mathcal D)+\log(1/\delta)))$. The following proposition sharpens this bound by removing the $\delta\log(1/\delta)$ term and gives explicit constants.
\begin{proposition}\label{prop:discrete-privacy}
Let $\eps>0$, $\delta\in[0,1]$, and let $\mathcal A$ be an $(\eps,\delta)$-differentially private algorithm. Then for every distribution $\mathcal D$ on a countable domain with $H(\mathcal D)<\infty$ and $S\sim\mathcal D^n$,
\[
    I(\mathcal A(S);S)\le n\left[\min\{\eps,\,\eps\tanh(\eps/2)+(1+\eps)\delta\}+\delta H(\mathcal D)+\delta\right].
\]
In particular, for $0<\eps\le1$,
\begin{equation}\label{eq:discrete-privacy-information}
    I(\mathcal A(S);S)\le n\left[\frac{\eps^2}{2}+\delta\bigl(H(\mathcal D)+3\bigr)\right].
\end{equation}
\end{proposition}
We prove Proposition~\ref{prop:discrete-privacy} in Appendix~\ref{app:privacy-information}. The case $\delta=0$ and the reduction of the general case to it, by moving each output distribution by at most $\delta$ in total variation distance, are standard, and they were used to bound the information revealed by private algorithms in~\cite[Proposition~C.1]{BrownBFST21-memorization}. This reduction adds the term $\hbin(\delta)$ to the bound. To avoid it, we bound directly the relative entropy between the output distribution on a record $x$ and the distribution of the output. The part of the logarithm of their density ratio above $\eps$ contributes at most $\delta(1+\log(1/q_x))$, where $q_x$ is the probability of $x$ under $\mathcal D$, and averaging over $x$ gives the term $\delta(H(\mathcal D)+1)$. We remark that the term $\delta H(\mathcal D)$ cannot be improved. The $(0,\delta)$-differentially private algorithm that outputs its dataset with probability $\delta$, and a fixed symbol otherwise, reveals exactly $n\delta H(\mathcal D)$ nats about $S$.

The restriction to discrete records is necessary. When $\delta>0$ and $\mathcal D$ is continuous (or $H(\mathcal D)=\infty$), the output of this algorithm has infinite information about $S$, since with probability $\delta$ it reveals $S$ exactly. For continuous records we instead bound the information revealed by algorithms with a finite number of possible outputs.
\begin{proposition}\label{prop:finite-output-privacy}
Let $M\ge2$ and let $\mathcal A$ be an $(\eps,\delta)$-differentially private algorithm that takes values in a set of size at most $M$. Then for every data distribution $\mathcal D$ and $S\sim\mathcal D^n$,
\begin{equation}\label{eq:finite-output-privacy}
    I(\mathcal A(S);S)\le n\left[\frac{\eps^2}{2}+2\hbin(\delta)+2\delta\log M\right].
\end{equation}
\end{proposition}

We prove Proposition~\ref{prop:finite-output-privacy} in Appendix~\ref{app:privacy-information}, following the standard approach. We first move each output distribution by at most $\delta$ in total variation distance to a distribution that is within a factor $e^{\eps}$ of the distribution of the output, using the conversion from approximate to pure differential privacy for local randomizers in~\cite[Lemma~3.7]{FeldmanMT21-clones} (see also~\cite[Lemma~3.7]{CheuUllman21-pan}). We then bound the effect of this move on the information using continuity of entropy, as in~\cite[Lemma~3]{CuffYu16-mi} for $(0,\delta)$-differential privacy and in the proof of~\cite[Proposition~3.5]{FeldmanKL25-memorization}.

In our lower bounds we apply both propositions conditionally on the population parameter. For an average-case problem $\bP=(\mathcal P_\theta)_{\theta\sim\Psi}$, conditional on $\theta$ the records are drawn independently from $\mathcal P_\theta$, and the randomness of the algorithm is independent of $\theta$. Differential privacy holds for all pairs of adjacent datasets, and therefore the propositions apply for each value of $\theta$. Averaging over the prior gives the same upper bounds on the excess memorization $\mem_n(\mathcal A,\bP)=I(\mathcal A(S);S\mid\theta)$ defined in eq.~\eqref{eq:mem}, with $\Ex_{\theta\sim\Psi}[H(\mathcal P_\theta)]$ in place of $H(\mathcal D)$ in Proposition~\ref{prop:discrete-privacy}.

\paragraph*{Discussion.}
For $\delta=0$, the bound $I(\mathcal A(S);S)\le n\eps^2/2$ is known, and it holds for independent records from arbitrary distributions. One way to derive the bound is to use the upper bound on the information that zero-concentrated differentially private algorithms reveal about independent records~\cite[Lemma~6.2]{BunSteinke16-zcdp}, since $\eps$-differential privacy implies $(\eps^2/2)$-zero-concentrated differential privacy~\cite[Proposition~1.4]{BunSteinke16-zcdp}. We also remark that independence of the records cannot be dropped. \citet[Lemma~2.6]{De12-lower} gives a distribution over datasets of size $n$ with dependent records and an $(\eps,\delta)$-differentially private algorithm whose output reveals $\Omega(n)$ information about the dataset, for $\delta$ exponentially small in $n$.

\subsection{Replicability and the agreement test}\label{sec:replicability}

We use the shared-randomness notion of replicability~\cite[Definition~1.1]{ImpagliazzoLPS22-reproducibility} (where it is referred to as $\rho$-reproducibility), and we require it only for the distributions in a given family. We write $\mathcal A(S;R)$ for the output of $\mathcal A$ on a sample $S$ with seed $R$, where the seed includes all the internal randomness of $\mathcal A$.
\begin{definition}\label{def:replicability}
An algorithm $\mathcal A$ is \emph{$\rho$-replicable} on a family $\mathcal P$ of distributions if for every $\mathcal D\in\mathcal P$,
\[
    \Pr[\mathcal A(S;R)=\mathcal A(S';R)]\ge1-\rho,
\]
where the samples $S,S'\sim\mathcal D^n$ and the seed $R$ are independent.
\end{definition}
Note that requiring replicability only for the distributions in $\mathcal P$ weakens the definition and therefore strengthens our lower bounds.

We now show that the output of the agreement test of Section~\ref{sec:overview} reveals little information about its sample, while the success probability decreases by at most the replicability parameter.
\begin{theorem}\label{thm:agreement-test}
Let $\mathcal P$ be a family of distributions and, for each $\mathcal D\in\mathcal P$, let $\Good(\mathcal D)$ be a set of successful outputs. Let $\mathcal A$ be a $\rho$-replicable algorithm on $\mathcal P$ that uses $n$ samples and satisfies $\Pr[\mathcal A(S;R)\in\Good(\mathcal D)]\ge1-\beta$ for every $\mathcal D\in\mathcal P$, where $S\sim\mathcal D^n$ and the seed $R$ are independent. Then there is an algorithm $\mathcal A'$ using $2n$ samples such that for every $\mathcal D\in\mathcal P$ and $\widetilde S\sim\mathcal D^{2n}$,
\[
    \Pr[\mathcal A'(\widetilde S)\in\Good(\mathcal D)]\ge1-\beta-\rho
    \quad\text{and}\quad
    I(\mathcal A'(\widetilde S);\widetilde S)\le\min\Bigl\{\frac3e,\ 2\rho+\rho\log\frac1\rho\Bigr\} .
\]
In particular, $\mem_{2n}(\mathcal A',\bP)\le\min\{3/e,\,2\rho+\rho\log(1/\rho)\}$ for every average-case problem $\bP=(\mathcal P_\theta)_{\theta\sim\Psi}$ with $\mathcal P_\theta\in\mathcal P$ for every $\theta$ in the support of $\Psi$.
\end{theorem}
\begin{proof}
The algorithm $\mathcal A'$ splits $\widetilde S$ into two blocks $S_1,S_2$ of size $n$, draws one seed $R$, and computes $Y_1=\mathcal A(S_1;R)$ and $Y_2=\mathcal A(S_2;R)$. It outputs $Y_1$ if $Y_1=Y_2$, and a new symbol $\bot$ otherwise. The output is successful whenever $Y_1\in\Good(\mathcal D)$ and $Y_1=Y_2$. By the union bound, this happens with probability at least $1-\beta-\rho$.

To bound the information we fix a seed $r$, let $p_r(y)=\Pr[\mathcal A(S;r)=y]$ for $S\sim\mathcal D^n$, and let $\nu(r)=\sum_yp_r(y)^2$. Given $R=r$, the outputs $Y_1$ and $Y_2$ are independent, and therefore $\Pr[Y_1=Y_2\mid R=r]=\nu(r)$. Thus, conditional on $R=r$, the output $Z=\mathcal A'(\widetilde S)$ has mass $p_r(y)^2$ on each value $y$ and mass $1-\nu(r)$ on $\bot$. Using $x\log(1/x)\le1/e$ for $x\in[0,1]$ we get that
\begin{align*}
    H(Z\mid R=r)
    &=\sum_y2p_r(y)^2\log\frac1{p_r(y)}+(1-\nu(r))\log\frac1{1-\nu(r)}\\
    &\le\frac2e\sum_yp_r(y)+\frac1e\le\frac3e .
\end{align*}
Further, let $q(r)=1-\nu(r)=\Pr[Y_1\ne Y_2\mid R=r]$. Since $\log(1/x)\le1/x-1$, we have $p_r(y)^2\log(1/p_r(y))\le p_r(y)-p_r(y)^2$, and therefore
\[
    H(Z\mid R=r)\le2\Bigl(\sum_yp_r(y)-\nu(r)\Bigr)+q(r)\log\frac1{q(r)}\le2q(r)+q(r)\log\frac1{q(r)}
\]
(with $0\log(1/0)=0$). The function $x\mapsto2x+x\log(1/x)$ is concave and nondecreasing on $[0,1]$, and $\Ex[q(R)]=\Pr[Y_1\ne Y_2]\le\rho$ by replicability. By Jensen's inequality, $H(Z\mid R)\le2\rho+\rho\log(1/\rho)$. The seed is independent of $\widetilde S$, and therefore
\[
    I(Z;\widetilde S)\le I(Z,R;\widetilde S)=I(Z;\widetilde S\mid R)\le H(Z\mid R)\le\min\Bigl\{\frac3e,\ 2\rho+\rho\log\frac1\rho\Bigr\} .
\]
The algorithm $\mathcal A'$ does not depend on $\mathcal D$ and therefore we obtain the bound on $\mem_{2n}(\mathcal A',\bP)$ by applying this bound for each value of $\theta$ and averaging over the prior.
\end{proof}

The logarithmic factor in the bound $2\rho+\rho\log(1/\rho)$ can be removed by taking the majority of three runs. Namely, if we run $\mathcal A$ on three independent samples with the same seed and output a value that occurs at least twice (or $\bot$ if there is none), then the success probability is still at least $1-\beta-\rho$ and the information about the sample is $O(\rho)$. We omit the proof.

When the failure probability $\beta$ is much smaller than $\rho$, most of the loss in the success probability comes from abstentions. Repeating the agreement test $L$ times with fresh samples and seeds, and outputting the first value on which the two runs agree, reduces the failure probability to $\rho^L+\beta/(1-\rho)$ for $\rho<1$, while the information about the sample remains bounded by a constant that depends only on $\rho$ (see Thm.~\ref{thm:agreement-boosted} in Appendix~\ref{app:boosted}, with $\rho_0=\rho$).

\section{Lower bounds for private and replicable algorithms}\label{sec:consequences}

In this section we combine the memorization lower bounds of Sections~\ref{sec:means}, \ref{sec:selection} and~\ref{sec:pca} with the information upper bounds of Section~\ref{sec:conversions}. For mean estimation we obtain the private lower bounds $\Omega(d/(\alpha\eps))$ and $\Omega(\sqrt d/(\alpha\eps))$ (for sufficiently small $\delta$) and the $\rho$-replicable lower bounds $\Omega(d^2/(\alpha^2\rho\log(1/\rho)))$ and $\Omega(d/(\alpha^2\rho\log(1/\rho)))$, and we show that the product Bernoulli bounds apply to normalized Euclidean and maximum-coordinate error. For selection we obtain the lower bounds $\Omega(\sqrt k\log(m/k)/(\alpha\eps))$ for $(\eps,\delta)$-differentially private selection (for sufficiently small $\delta$) and $\Omega(k\log^2(m/k)/(\alpha^2\rho\log(1/\rho)))$ for $\rho$-replicable selection. For PCA we recover the known lower bound for private PCA, obtain a lower bound of $\Omega(d^2/(\gamma\alpha\rho\log(1/\rho)))$ samples for $\rho$-replicable PCA, and derive gap-free lower bounds by choosing the spike in proportion to the target loss. We then compare our replicable lower bounds with those implied by the reduction from replicability to approximate differential privacy.

\subsection{Mean estimation}\label{sec:means-lower}

\paragraph*{Gaussian means.}

Our information upper bound for approximate differential privacy on continuous records (Proposition~\ref{prop:finite-output-privacy}) applies only to algorithms with a finite range. We therefore round an accurate estimate to a finite set, at the cost of a factor 2 in the error.

\begin{lemma}\label{lem:gaussian-quantization}
Let $\theta\sim N(0,(100\alpha^2/d)I_d)$ be as in Theorem~\ref{thm:gaussian-memorization}. There exists a deterministic map $f\colon\Re^d\to\Re^d$ with at most $201^d$ values such that for every $\beta\in[0,1]$ and every random variable $U\in\Re^d$ jointly distributed with $\theta$,
\[
 \Pr[\|U-\theta\|_2\le\alpha]\ge1-\beta
 \quad\text{implies}\quad
 \Pr[\|f(U)-\theta\|_2\le2\alpha]\ge1-\beta-\frac1{100}.
\]
\end{lemma}
\begin{proof}
Let $B$ be the Euclidean ball of radius $100\alpha$ centered at the origin. By the standard volume argument, a maximal $\alpha$-separated subset of $B$ is an $\alpha$-net of $B$ of size at most $(1+200)^d$. We let $f(u)$ be a point of this net nearest to the projection of $u$ onto $B$. If $\theta\in B$, then the projection onto the convex set $B$ does not increase the distance to $\theta$, and the rounding increases it by at most $\alpha$. Thus $\|f(U)-\theta\|_2\le\|U-\theta\|_2+\alpha$ whenever $\theta\in B$. In addition, $\Ex\|\theta\|_2^2=100\alpha^2$, and therefore $\Pr[\theta\notin B]\le1/100$ by Markov's inequality. The claim follows by the union bound.
\end{proof}

Combining Theorem~\ref{thm:gaussian-memorization} and Lemma~\ref{lem:gaussian-quantization} with the information upper bounds of Section~\ref{sec:conversions} we obtain the following lower bounds.

\begin{theorem}\label{thm:gaussian-lower}
Let $d\ge1$ and $\alpha>0$, and let $\mathcal A$ be an algorithm that, given $n$ samples from $N(\theta,I_d)$, satisfies
\[
 \Pr[\|\mathcal A(S)-\theta\|_2\le\alpha]\ge\frac{99}{100}
 \qquad\text{for every }\theta\in\Re^d,
\]
where $S\sim N(\theta,I_d)^n$ and the probability is over $S$ and the randomness of $\mathcal A$. If $\mathcal A$ is $(\eps,\delta)$-differentially private, where $0<\eps\le1$, then
\begin{equation}\label{eq:gaussian-private-exact}
 n^2\ge\frac{d^2}
 {300\alpha^2\bigl(\eps^2/2+2\hbin(\delta)+2\delta d\log201\bigr)}.
\end{equation}
In particular, if $2\hbin(\delta)+2\delta d\log201\le\eps^2/2$, then
\[
 n\ge\frac{d}{18\alpha\eps}.
\]
Furthermore, if $\mathcal A$ is $\rho$-replicable on the family of Gaussian distributions with identity covariance for some $0<\rho\le1/100$, then
\begin{equation}\label{eq:gaussian-replicable}
 n\ge\frac{d^2}{1200\,\alpha^2\rho\log(1/\rho)}.
\end{equation}
\end{theorem}
\begin{proof}
Let $\bP$ be the average-case problem of Theorem~\ref{thm:gaussian-memorization}. The accuracy guarantee of $\mathcal A$ holds for every $\theta$ and thus also with probability at least $99/100$ when $\theta$ is drawn from the prior of $\bP$.

For the privacy claim we consider the algorithm $f\circ\mathcal A$, where $f$ is the map of Lemma~\ref{lem:gaussian-quantization}. This algorithm is $(\eps,\delta)$-differentially private by post-processing and takes at most $201^d$ values. By Lemma~\ref{lem:gaussian-quantization}, its error is at most $2\alpha$ with probability at least $98/100\ge19/20$. Therefore Theorem~\ref{thm:gaussian-memorization} implies that $\mem_n(f\circ\mathcal A,\bP)\ge d^2/(300n\alpha^2)$. At the same time, Proposition~\ref{prop:finite-output-privacy} with $M=201^d$, applied for each fixed value of $\theta$ and averaged over the prior, implies that
\[
 \mem_n(f\circ\mathcal A,\bP)
 \le n\left[\frac{\eps^2}{2}+2\hbin(\delta)+2\delta d\log201\right].
\]
Combining the two bounds we obtain eq.~\eqref{eq:gaussian-private-exact}. If $2\hbin(\delta)+2\delta d\log201\le\eps^2/2$, then the bracket is at most $\eps^2$, and we get that $n\ge d/(\sqrt{300}\,\alpha\eps)\ge d/(18\alpha\eps)$.

For the replicability claim we apply Theorem~\ref{thm:agreement-test} to $\mathcal A$ with $\beta=1/100$, where the successful outputs for $N(\theta,I_d)$ are the points within distance $\alpha$ of $\theta$, and we replace the abstention symbol by the zero vector. The resulting algorithm $\mathcal A'$ uses $2n$ samples and, for every $\theta$, has error at most $\alpha$ with probability at least $98/100\ge19/20$. By Theorem~\ref{thm:agreement-test} and data processing (the replacement is post-processing), $\mem_{2n}(\mathcal A',\bP)\le2\rho+\rho\log(1/\rho)\le2\rho\log(1/\rho)$ (since $\rho\le1/100$). Theorem~\ref{thm:gaussian-memorization} with $2n$ samples now implies that
\[
 \frac{d^2}{600n\alpha^2}\le\mem_{2n}(\mathcal A',\bP)\le2\rho\log(1/\rho),
\]
which is eq.~\eqref{eq:gaussian-replicable}.
\end{proof}

The private lower bound $d/(18\alpha\eps)$ recovers the rate of the lower bound~\cite[Lemma~6.7]{KamathLSU19-distributions} for expected squared error. For the unnormalized Euclidean error and a constant replicability parameter, eq.~\eqref{eq:gaussian-replicable} recovers the lower bound~\cite[Corollary~4.44]{HopkinsIKLY24-replicability}, which shows that $\rho$-replicable estimation of the mean of $N(\theta,I_d)$ with failure probability $\beta\le\rho<1/16$ requires $\Omega(d^2/(\rho^2\alpha^2))$ samples. This bound has the optimal inverse-square dependence on $\rho$, whereas eq.~\eqref{eq:gaussian-replicable} depends on $\rho$ through the factor $1/(\rho\log(1/\rho))$. \citet[Corollary~4.39]{HopkinsIKLY24-replicability} also show that this bound is tight by giving a $\rho$-replicable algorithm that achieves Euclidean error $\alpha$ with probability $1-\beta$ using $O((d+\log(1/\beta))d/(\alpha^2\rho^2))$ samples from any distribution with covariance at most $I_d$.

\paragraph*{Product Bernoulli means.}

Combining Theorem~\ref{thm:boolean-memorization} with the information upper bounds of Section~\ref{sec:conversions} we obtain the following lower bounds for product Bernoulli mean estimation.

\begin{corollary}\label{cor:boolean-lower}
Let $d\ge1$ and $0<\alpha\le1/240$, and let $\mathcal A$ be an algorithm that, given $n$ samples from a product Bernoulli distribution $\mathcal D$ on $\{0,1\}^d$ with mean $\theta$, satisfies
\[
 \Pr\left[\frac1d\|\mathcal A(S)-\theta\|_1\le\alpha\right]\ge\frac{99}{100}
 \qquad\text{for every such }\mathcal D,
\]
where $S\sim\mathcal D^n$. If $\mathcal A$ is $(\eps,\delta)$-differentially private, where $0<\eps\le1$, then
\[
 n^2\ge\frac{c_{\mathrm B}d}
 {240^2\alpha^2\bigl(\eps^2/2+\delta(d\log2+3)\bigr)}.
\]
In particular, if $\delta(d\log2+3)\le\eps^2/2$, then
\[
 n\ge\frac{\sqrt{c_{\mathrm B}d}}{240\alpha\eps}.
\]
Furthermore, if $\mathcal A$ is $\rho$-replicable on the family of product Bernoulli distributions on $\{0,1\}^d$ for some $0<\rho\le1/100$, then
\[
 n\ge\frac{c_{\mathrm B}d}{230400\,\alpha^2\rho\log(1/\rho)}.
\]
\end{corollary}
\begin{proof}
Let $\bP$ be the average-case problem of Theorem~\ref{thm:boolean-memorization}. Its prior is supported on means in $(0,1)^d$, and therefore the accuracy guarantee of $\mathcal A$ also holds with probability at least $99/100\ge19/20$ when $\theta$ is drawn from the prior.

For the privacy claim we note that, for each $\theta$, a record takes values in $\{0,1\}^d$ and therefore has entropy at most $d\log2$. Thus the information bound of Proposition~\ref{prop:discrete-privacy} (eq.~\eqref{eq:discrete-privacy-information}), applied for each fixed value of $\theta$ and averaged over the prior, implies that
\[
 \mem_n(\mathcal A,\bP)\le n\left[\frac{\eps^2}{2}+\delta(d\log2+3)\right].
\]
Combining this with the lower bound $c_{\mathrm B}d/(240^2n\alpha^2)$ of Theorem~\ref{thm:boolean-memorization} we obtain the first bound. If $\delta(d\log2+3)\le\eps^2/2$, then the bracket is at most $\eps^2$, and we get that $n\ge\sqrt{c_{\mathrm B}d}/(240\alpha\eps)$.

For the replicability claim we apply Theorem~\ref{thm:agreement-test} to $\mathcal A$ with $\beta=1/100$ and replace the abstention symbol by a fixed vector. As in the proof of Theorem~\ref{thm:gaussian-lower}, the resulting algorithm $\mathcal A'$ uses $2n$ samples, has normalized error at most $\alpha$ with probability at least $98/100\ge19/20$ for every $\theta$, and satisfies $\mem_{2n}(\mathcal A',\bP)\le2\rho\log(1/\rho)$. Theorem~\ref{thm:boolean-memorization} with $2n$ samples now implies that
\[
 \frac{c_{\mathrm B}d}{2\cdot240^2n\alpha^2}\le2\rho\log(1/\rho),
\]
and we obtain the claimed bound since $4\cdot240^2=230400$.
\end{proof}

Corollary~\ref{cor:boolean-lower} recovers the rate of the fingerprinting lower bounds for one-way marginals. \citet[Corollary~3.8]{BunUV14-fingerprinting} prove the lower bound $\widetilde\Omega(\sqrt d/\alpha)$ for constant $\eps$ and $\delta=o(1/n)$, and \citet[Theorem~1.1]{SteinkeUllman15-pure-approx} prove the lower bound $\Omega(\sqrt{d\log(1/\delta)}/(\alpha\eps))$ for expected error and $2^{-\Omega(n)}\le\delta\le1/n^{1+\Omega(1)}$. Both bounds are stated for the empirical problem of estimating the one-way marginals of a dataset (we discuss the relation between the two problems at the end of this section). For the population problem, \citet[Lemma~6.2]{KamathLSU19-distributions} prove the rate $\sqrt d/(\alpha\eps)$ (after normalizing the error by $\sqrt d$) for expected squared Euclidean error and $\delta$ of order $1/n$.

For normalized $\ell_1$ error, \citet[Theorem~B.8]{HopkinsLYY25-rl} prove that $\rho$-replicable mean estimation requires $\Omega(d/(\rho^2\alpha^2\log^6d))$ samples. For a constant replicability parameter our bound recovers this lower bound without the factor $\log^6d$, but that bound has the inverse-square dependence on $\rho$.

Our lower bound also applies to the normalized Euclidean error $\|U-\theta\|_2/\sqrt d$ and to the maximum-coordinate error $\|U-\theta\|_\infty$, since $d^{-1}\|x\|_1\le\|x\|_2/\sqrt d\le\|x\|_\infty$ for every $x\in\Re^d$. For normalized $\ell_1$ and Euclidean error our bound is tight. Indeed, product Bernoulli distributions have covariance at most $I_d/4$, and therefore the algorithm in~\cite[Corollary~4.39]{HopkinsIKLY24-replicability} with Euclidean error $\alpha\sqrt d$ uses $O(d/\alpha^2)$ samples at constant replicability and success probability.

\paragraph*{Discussion.}
The dimension factors in Theorem~\ref{thm:gaussian-lower} depend on the normalization of the error. For Euclidean error $\alpha\sqrt d$ (that is, root-mean-square error $\alpha$ per coordinate) the private lower bound becomes $\Omega(\sqrt d/(\alpha\eps))$ and the replicable lower bound becomes $\Omega(d/(\alpha^2\rho\log(1/\rho)))$. For product Bernoulli means with normalized Euclidean error, \citet[Theorem~4.41]{HopkinsIKLY24-replicability} prove the lower bound $\Omega(d/(\rho^2\alpha^2))$ when $\alpha<1/(10\sqrt d)$ (that is, when the Euclidean error is below $1/10$) and $\beta\le\rho<1/16$. For a constant replicability parameter our bound gives the same lower bound $\Omega(d/\alpha^2)$ for every $\alpha\le1/240$. The other known replicable lower bounds for product Bernoulli means are for maximum-coordinate error. \citet[Theorem~5.3]{BunGHI23-stability} prove that $\widetilde\Omega(d)$ samples are necessary at constant accuracy and replicability. \citet[Theorem~1.9]{HopkinsIKLY24-replicability} show that $\widetilde\Theta(d/(\rho^2\alpha^2))$ samples are necessary and sufficient for this error notion, where the lower bound~\cite[Theorem~4.46]{HopkinsIKLY24-replicability} loses a factor $\log^3d$. Thus, for a constant replicability parameter, our bound gives the lower bound $\Omega(d/\alpha^2)$ for maximum-coordinate error without the logarithmic factor (but without the inverse-square dependence on $\rho$ of these bounds).

The lower bound~\cite[Lemma~6.7]{KamathLSU19-distributions} for Gaussian means allows $\delta$ up to roughly $\sqrt d/(Rn)$ for means in $[-R,R]^d$, whereas our bound in Theorem~\ref{thm:gaussian-lower} requires $\delta$ to be at most of order $\eps^2/d$ (up to a logarithmic factor). We also note that our private lower bound for Gaussian means captures only the cost of privacy (the nonprivate requirement of order $d/\alpha^2$ samples applies as well). For product Bernoulli means, our bound in Corollary~\ref{cor:boolean-lower} requires $\delta$ to be at most of order $\eps^2/d$. For $n$ of order $\sqrt d/(\alpha\eps)$, this requirement is more restrictive than $\delta=o(1/n)$ whenever the privacy term $\sqrt d/(\alpha\eps)$ exceeds the nonprivate term $1/\alpha^2$. Our bound also misses the factor $\sqrt{\log(1/\delta)}$ in the bound~\cite[Theorem~1.1]{SteinkeUllman15-pure-approx}.

\paragraph*{Population and empirical accuracy.}
Our results are stated for estimating the population mean $\theta$, whereas the lower bounds in~\cite{BunUV14-fingerprinting,SteinkeUllman15-pure-approx} are for the empirical mean $\overline X$ of the dataset. By Hoeffding's inequality and the union bound, an algorithm whose output is within $\alpha$ of $\overline X$ with probability $1-\beta$ (in maximum-coordinate or normalized $\ell_1$ error) is within $2\alpha$ of $\theta$ with probability at least $1-\beta-2de^{-2n\alpha^2}$. Since Corollary~\ref{cor:boolean-lower} assumes success probability $99/100$, this argument transfers our lower bounds (at accuracy $2\alpha$) to the empirical problem only when $2de^{-2n\alpha^2}\le1/100$, that is, for $n\ge\log(200d)/(2\alpha^2)$, which is not enough to recover the empirical lower bounds.

\subsection{Selection}\label{sec:selection-lower}

We now derive lower bounds for both private and replicable algorithms on the task of selection, by combining the memorization bound~\eqref{eq:selection-memorization} with the information upper bounds of Section~\ref{sec:conversions}.
\begin{theorem}\label{thm:selection-lower}
Let $m,k$ be positive integers with $m/k\ge e^{64}$ and let $0<\alpha\le1/16$. Suppose that an algorithm $\mathcal A$ uses $n$ samples and solves $(m,k)$-selection with accuracy $\alpha$ and failure probability at most $1/100$ for every product Bernoulli distribution on $\{0,1\}^m$. If it is $(\eps,\delta)$-differentially private, where $0<\eps\le1$, then
\[
 n^2\ge\frac{k\log^2(m/k)}
 {2048\,\alpha^2\bigl(\eps^2/2+\delta(m\log2+3)\bigr)} .
\]
In particular, if $\delta(m\log2+3)\le\eps^2/2$, then
\[
 n\ge\frac{\sqrt k\log(m/k)}{46\,\alpha\eps} .
\]
Furthermore, if it is $\rho$-replicable on this family for some $0<\rho\le1/100$, then
\[
 n\ge\frac{k\log^2(m/k)}{8192\,\alpha^2\rho\log(1/\rho)} .
\]
\end{theorem}
\begin{proof}
Let $\bP$ be the average-case problem of Theorem~\ref{thm:selection-memorization}. Under its prior, $\mathcal A$ succeeds with probability at least $99/100\ge19/20$, and therefore the memorization bound (eq.~\eqref{eq:selection-memorization}) holds. Conditional on $\theta$, the records are drawn i.i.d.\ from a product Bernoulli distribution on $\{0,1\}^m$, whose entropy is at most $m\log2$. Therefore the information bound of Proposition~\ref{prop:discrete-privacy} (eq.~\eqref{eq:discrete-privacy-information}), applied for each fixed value of $\theta$ and averaged over the prior, implies that
\[
 \mem_n(\mathcal A,\bP)\le n\left[\frac{\eps^2}2+\delta(m\log2+3)\right] .
\]
Combining this with~\eqref{eq:selection-memorization} gives the first claim. To obtain the bound in the special case we note that if $\delta(m\log2+3)\le\eps^2/2$, then the bracket is at most $\eps^2$, and that $\sqrt{2048}<46$.

For replicability, we apply Theorem~\ref{thm:agreement-test} with $\beta=1/100$, where the successful outputs for the product Bernoulli distribution with mean $\theta$ are the $k$-element sets $T$ with $\min_{j\in T}\theta_j\ge\theta_{(k)}-\alpha$, and we replace the abstention symbol by a fixed $k$-element subset of $[m]$. As in the proof of Theorem~\ref{thm:gaussian-lower}, the resulting algorithm $\mathcal A'$ uses $2n$ samples, succeeds with probability at least $98/100\ge19/20$ on every product Bernoulli distribution, and satisfies $\mem_{2n}(\mathcal A',\bP)\le2\rho\log(1/\rho)$. Therefore, by the memorization bound (eq.~\eqref{eq:selection-memorization}) for $2n$ samples, we obtain that
\[
 \frac{k\log^2(m/k)}{4096\,n\alpha^2}\le2\rho\log(1/\rho) ,
\]
which gives the second claim.
\end{proof}

For $k=1$ and a constant replicability parameter, Theorem~\ref{thm:selection-lower} shows that replicable selection requires $\Omega(\log^2m/\alpha^2)$ samples, whereas the private lower bound is $\Omega(\log m/(\alpha\eps))$. For general $k$, our private lower bound recovers the $\sqrt k\log(m/k)$ dependence that \citet[Corollary~13]{SteinkeUllman17-selection} prove for constant accuracy and $(1,1/(nm))$-differential privacy. It also applies to their privacy parameters, since the condition $\delta(m\log2+3)\le\eps^2/2$ holds for $\eps=1$ and $\delta=1/(nm)$ whenever $n\ge2$.

For $k=1$ and arbitrary distributions on $\{0,1\}^m$, the dependence on $m$ can also be derived from known results on agnostic learning of finite classes. Proper agnostic learning of a class of $m$ hypotheses is the special case of selection with $k=1$ in which a record is the vector of indicators of the hypotheses being correct on one labeled example (and the coordinates of a record are, in general, correlated). For classes of $m$ hypotheses and VC dimension $\log_2m$, \citet[Theorem~5.6]{BunGHI23-stability} prove a lower bound of $\widetilde\Omega(\log^2m)$ samples, which \citet[Theorem~B.9]{HopkinsLYY25-rl} improve to $\widetilde\Omega(\log^2m/(\alpha^2\rho^2))$ (where $\widetilde\Omega$ hides factors polylogarithmic in $\log m$). In comparison, our lower bound holds already for product Bernoulli distributions, applies to every $k$ with the factor $\log^2(m/k)$, and has no polylogarithmic losses. However, its dependence on the replicability parameter is $1/(\rho\log(1/\rho))$ rather than $1/\rho^2$.

\paragraph*{Discussion.}
\citet[Corollary~13]{SteinkeUllman17-selection} show that $n\ge\frac1{14}\sqrt k\log(m/(16k+208))$ when $m\ge\max\{16k,2^{24}\}$. Their lower bound applies under a weaker accuracy requirement, namely that the expected sum of the means of the selected coordinates is within $k/10$ of the expected largest sum of $k$ means (where the expectations are over their prior, the sample and the algorithm). We note that Lemma~\ref{lem:ordering-information} also applies when only a constant fraction of the selected coordinates lies in the upper tail. However, an average-quality guarantee does not directly imply this weaker condition.

\subsection{Rank-one Gaussian PCA}\label{sec:pca-consequences}

Combining Theorem~\ref{thm:pca-memorization} with the information upper bounds of Section~\ref{sec:conversions} we obtain the following lower bounds.

\begin{theorem}\label{thm:pca-lower}
There are absolute constants $c_0,c_1>0$ with the following property. Let $d\ge2$, $0<\gamma\le1$ and $0<\alpha\le c_0\gamma$. Suppose that an algorithm $\mathcal A$ uses $n$ samples, outputs rank-one orthogonal projectors and satisfies, for every $v\in\mathbb S^{d-1}$,
\[
 \Pr_{S\sim\mathcal P_v^n,\mathcal A}\bigl[L_v(\mathcal A(S))\le\alpha\bigr]\ge\frac{99}{100}.
\]
Then $n\ge c_1d/(\gamma\alpha)$. If $\mathcal A$ is $(\eps,\delta)$-differentially private, where $0<\eps\le1$ and
\begin{equation}\label{eq:pca-delta}
 \delta d+\hbin(\delta)\le\eps^2,
\end{equation}
then
\begin{equation}\label{eq:pca-private}
 n\ge c_1\left(\frac d{\gamma\alpha}+\frac d{\eps\sqrt{\gamma\alpha}}\right).
\end{equation}
Furthermore, if $\mathcal A$ is $\rho$-replicable on the family $(\mathcal P_v)_{v\in\mathbb S^{d-1}}$ for some $0<\rho\le1/100$, then
\begin{equation}\label{eq:pca-replicable}
 n\ge c_1\frac{d^2}{\gamma\alpha\rho\log(1/\rho)} .
\end{equation}
The same conclusions hold if the accuracy assumption is replaced by $\Ex_{S\sim\mathcal P_v^n,\mathcal A}[L_v(\mathcal A(S))]\le\alpha$ for every $v\in\mathbb S^{d-1}$.
\end{theorem}

The first bound is the sample complexity without privacy or replicability, which the empirical principal direction achieves up to a constant factor (by the moment bound~\cite[Corollary~2]{KoltchinskiiLounici14-covariance} and the Davis--Kahan theorem in the form of~\cite[Theorem~2]{YuWS15-davis-kahan}). Thus privacy requires the additional term $d/(\eps\sqrt{\gamma\alpha})$, while replicability multiplies the sample complexity by the dimension.

As discussed in Section~\ref{sec:related}, the private rate in eq.~\eqref{eq:pca-private} is known for the expected loss, for pure differential privacy~\cite[Theorem~5.3]{LiuKJO22-dppca} and for polynomially small $\delta$~\cite[Theorem~3]{LiCXZ24-federated-pca} (the result there for a single client gives this rate since $\Ex[L_v(\widehat\Pi)]=(\gamma/2)\Ex\|\widehat\Pi-vv^\top\|_{\mathrm F}^2$). We recover this rate through a memorization lower bound, which also applies to algorithms that have loss at most $\alpha$ with probability $99/100$.

To prove Theorem~\ref{thm:pca-lower} we use the finite post-processing of Theorem~\ref{thm:pca-memorization} together with Proposition~\ref{prop:finite-output-privacy} for privacy, and the agreement test of Theorem~\ref{thm:agreement-test} for replicability.

\begin{proof}[Proof of Theorem~\ref{thm:pca-lower}]
We denote by $c_0'$ and $c_1'$ the constants of Theorem~\ref{thm:pca-memorization}, and we may assume that $c_1'\le1/12$ (decreasing $c_1'$ only weakens the conclusions of that theorem). We set $c_0=c_0'/10$. The accuracy assumption for every $v$ implies the accuracy assumption of Theorem~\ref{thm:pca-memorization} for its prior $\Psi$, and therefore $n\ge c_1'd/(\gamma\alpha)$.

For the privacy claim, let $U$ be the post-processing of $\mathcal A(S)$ given by Theorem~\ref{thm:pca-memorization}. It is $(\eps,\delta)$-differentially private by post-processing and takes at most $2^{d-1}$ values. Proposition~\ref{prop:finite-output-privacy}, applied for each fixed $v$ and averaged over $v\sim\Psi$, implies that
\[
 I(U;S\mid v)
 \le n\Bigl[\frac{\eps^2}2+2\hbin(\delta)+2\delta(d-1)\log2\Bigr]
 \le n\Bigl[\frac{\eps^2}2+2\bigl(d\delta+\hbin(\delta)\bigr)\Bigr]
 \le3n\eps^2,
\]
where we used that $\log2\le1$ and, in the last step, condition~\eqref{eq:pca-delta}. Combining this with the lower bound $I(U;S\mid v)\ge c_1'd^2/(n\gamma\alpha)$, we get that $n\ge\sqrt{c_1'/3}\,d/(\eps\sqrt{\gamma\alpha})\ge c_1'd/(\eps\sqrt{\gamma\alpha})$. Together with the first bound, we get that $n\ge(c_1'/2)\bigl(d/(\gamma\alpha)+d/(\eps\sqrt{\gamma\alpha})\bigr)$.

For the replicability claim, we apply Theorem~\ref{thm:agreement-test} to $\mathcal A$ with $\beta=1/100$, where the successful outputs for $\mathcal P_v$ are the projectors $\widehat\Pi$ with $L_v(\widehat\Pi)\le\alpha$, and we replace the abstention symbol by $e_1e_1^\top$. The resulting algorithm $\mathcal A'$ uses $2n$ samples, and for every $v$ it outputs a rank-one orthogonal projector with loss at most $\alpha$ with probability at least $98/100\ge3/4$. By Theorem~\ref{thm:agreement-test} and data processing (the replacement is post-processing), $\mem_{2n}(\mathcal A',\bP)\le2\rho\log(1/\rho)$ for $\bP=(\mathcal P_v)_{v\sim\Psi}$. Theorem~\ref{thm:pca-memorization} with $2n$ samples now implies that
\[
 c_1'\frac{d^2}{2n\gamma\alpha}\le2\rho\log(1/\rho),
\]
and therefore $n\ge(c_1'/4)\,d^2/(\gamma\alpha\rho\log(1/\rho))$.

Under the expected-loss assumption, Markov's inequality implies that $L_v(\mathcal A(S))\le10\alpha$ with probability at least $9/10$ for every $v$. Since $10\alpha\le c_0'\gamma$, the arguments above apply with accuracy $10\alpha$. The success probability is $9/10\ge3/4$ for the first two claims and at least $9/10-\rho\ge3/4$ after the agreement test, and the resulting bounds are those above with $\alpha$ replaced by $10\alpha$. Thus all the claims hold with $c_0=c_0'/10$ and $c_1=c_1'/40$.
\end{proof}

\subsubsection{Gap-free consequences}\label{sec:pca-gap-free}

We now obtain lower bounds for PCA without any assumption on the eigengap, by choosing the spike in proportion to the target loss. For a general covariance matrix $\Sigma$ we measure the loss of a rank-one orthogonal projector $\widehat\Pi$ by
\[
 L_\Sigma(\widehat\Pi)\dfn\lambda_1(\Sigma)-\operatorname{tr}(\Sigma\widehat\Pi),
\]
which is nonnegative since $w^\top\Sigma w\le\lambda_1(\Sigma)$ for every unit vector $w$. Note that $L_{\Sigma_v}=L_v$.
\begin{corollary}\label{cor:pca-gap-free}
There are absolute constants $c_0,c_1>0$ such that the following holds for $d\ge2$ and $0<\alpha\le c_0$. Suppose that an algorithm, given $n$ independent observations from $N(0,\Sigma)$, outputs a rank-one orthogonal projector $\widehat\Pi$ with $\Ex[L_\Sigma(\widehat\Pi)]\le\alpha$ for every $\Sigma$ such that $I_d\preceq\Sigma\preceq2I_d$. If the algorithm is $(\eps,\delta)$-differentially private, where $0<\eps\le1$ and $\delta d+\hbin(\delta)\le\eps^2$, then
\[
 n\ge c_1\left(\frac d{\alpha^2}+\frac d{\eps\alpha}\right).
\]
If the algorithm is $\rho$-replicable on this family of Gaussian distributions for some $0<\rho\le1/100$, then
\[
 n\ge c_1\frac{d^2}{\alpha^2\rho\log(1/\rho)} .
\]
Both conclusions also hold if the accuracy assumption is replaced by $\Pr[L_\Sigma(\widehat\Pi)\le\alpha]\ge99/100$ for every $\Sigma$ in the family.
\end{corollary}
\begin{proof}
We denote by $c_0'$ and $c_1'$ the constants of Theorem~\ref{thm:pca-lower}, and we may assume that $c_0'\le1$ (decreasing $c_0'$ only restricts the range of $\alpha$ in that theorem). For $0<\gamma\le1$ the covariance matrices $\Sigma_v$ satisfy $I_d\preceq\Sigma_v\preceq2I_d$. Thus the algorithm satisfies the assumptions of Theorem~\ref{thm:pca-lower} on the spiked family with spike $\gamma$ (in the expected-loss form, or in the high-probability form for the last claim), and replicability on the whole family implies replicability on the spiked family. We apply Theorem~\ref{thm:pca-lower} with $\gamma=\alpha/c_0'$, which satisfies $\gamma\le1$ for $\alpha\le c_0'$. Then $d/(\gamma\alpha)=c_0'd/\alpha^2$, $d/(\eps\sqrt{\gamma\alpha})=\sqrt{c_0'}\,d/(\eps\alpha)$ and $d^2/(\gamma\alpha)=c_0'd^2/\alpha^2$, which gives the claims with $c_0=c_0'$ and $c_1=c_0'c_1'$.
\end{proof}

The private lower bound in Corollary~\ref{cor:pca-gap-free} is tight up to polylogarithmic factors (for constant success probability). For Gaussian distributions with a known top eigenvalue $\lambda_1(\Sigma)$, \citet[Theorem~6]{GuKTY26-streaming-pca} give an $(\eps,\delta)$-differentially private algorithm that uses $O(d/\alpha^2+d/(\eps\alpha))$ samples, up to factors polylogarithmic in $n$, $d$, $1/\alpha$ and $1/\delta$, and outputs a direction with loss at most $\alpha\lambda_1(\Sigma)$ with probability $2/3$. Our lower bound also applies to algorithms that know $\lambda_1(\Sigma)$, since its proof uses only spiked covariance matrices with a fixed spike.

\paragraph*{Discussion.}
The proof of the private lower bound~\cite[Theorem~3]{LiCXZ24-federated-pca} (Appendix~A.4 there) fixes both the spike and the noise eigenvalues, as we do here, and relies on a matrix version of van Trees' inequality. Our bound requires $\delta d+\hbin(\delta)\le\eps^2$, whereas \citet{LiCXZ24-federated-pca} require $(d+\sqrt{dn})\delta^{0.9}\le c\,n\eps^2$ for a small absolute constant $c$ (neither condition implies the other).

\subsection{Comparison with the reduction to differential privacy}\label{sec:reduction-comparison}

The reduction from replicability to approximate differential privacy~\cite[Theorem~3.1]{BunGHI23-stability} converts a $1/100$-replicable algorithm that uses $n$ samples and fails with probability $\beta$ into an $(\eps,\delta)$-differentially private algorithm that uses $n\cdot O(\log(1/\delta)\log(1/\beta)/\eps+\log^2(1/\beta))$ samples and fails with probability $O(\beta\log(1/\beta))$. Therefore, for constant $\eps$ and $\beta$, a private lower bound on the number of samples gives a replicable lower bound that is smaller by a factor of $O(\log(1/\delta))$. For comparison, we note that our memorization lower bounds are inversely proportional to the sample size. Since the information upper bound of Proposition~\ref{prop:discrete-privacy} grows linearly with the sample size while the one of Theorem~\ref{thm:agreement-test} does not depend on it, each of our replicable lower bounds is the square of the corresponding private lower bound (for constant $\eps$ and $\rho$). Thus the reduction gives replicable lower bounds that are, up to a factor of $\log(1/\delta)$, the square roots of ours. For example, for product Bernoulli means the private lower bound $\Omega(\sqrt d/(\alpha\eps))$ gives the replicable lower bound $\Omega(\sqrt d/(\alpha\log(1/\delta)))$ (with $\delta$ small enough for the private lower bound to hold), compared with the bound $\Omega(d/\alpha^2)$ of Corollary~\ref{cor:boolean-lower}. For Gaussian means with error $\alpha\le1$ and for PCA, the replicable lower bounds given by the reduction are smaller than the number of samples needed without replicability.

\section{Matching upper bounds on excess memorization}\label{sec:tightness}

In this section we give direct algorithms whose excess memorization matches our lower bounds up to constant factors for mean estimation (Section~\ref{sec:mean-tightness}), top-$k$ selection when $k\le m^{1-c}$ (Section~\ref{sec:selection-tightness}), and rank-one Gaussian PCA (Section~\ref{sec:pca-tightness}), whenever $n$ is at least the sample complexity without privacy. In each case the upper bound holds on every distribution $\mathcal D$ in the family, and therefore the same bound holds on $\mem_n(\mathcal A,\bP)=\Ex_{\theta\sim\Psi}[\mem_n(\mathcal A,\mathcal P_\theta)]$ for every prior $\Psi$ on the family.

We note that matching upper bounds on excess memorization up to logarithmic factors can also be derived from known sample complexity upper bounds for $(\eps,\delta)$-differentially private algorithms. Indeed, by Proposition~\ref{prop:finite-output-privacy} (after rounding the output to a fine net when needed), an $(\eps,\delta)$-differentially private algorithm has excess memorization $O(n\eps^2)$ on every distribution when $\delta$ is sufficiently small (polynomially small in the parameters suffices). Our memorization lower bounds have the form $\Lambda^2/n$, and the corresponding private lower bounds are $\Omega(\Lambda/\eps)$. Thus a private algorithm that achieves the target accuracy using $\widetilde O(\Lambda/\eps)$ samples (such as the Gaussian mechanism for mean estimation~\cite{DworkKMMN06-ourdata}, the exponential mechanism with advanced composition for selection~\cite{DworkRoth14-book}, and the private PCA algorithm in~\cite[Corollary~5.2]{LiuKJO22-dppca}) has excess memorization $\widetilde O(\Lambda^2/n)$ when $\eps$ is chosen proportional to $\Lambda/n$. Below we show that for all three problems these logarithmic factors can be removed.

\subsection{Mean estimation}\label{sec:mean-tightness}

Adding isotropic Gaussian noise to the empirical mean gives matching upper bounds on excess memorization for both Gaussian mean estimation (Theorem~\ref{thm:gaussian-memorization}) and product Bernoulli mean estimation (Theorem~\ref{thm:boolean-memorization}).
\begin{proposition}\label{prop:mean-memorization-upper}
Let $d\ge1$ and $\alpha>0$.
\begin{enumerate}
\item For every $n\ge200d/\alpha^2$, there is a randomized algorithm $\mathcal A$ such that for every distribution $\mathcal D$ on $\Re^d$ with mean $\theta$ and covariance $\Sigma$ satisfying $\operatorname{tr}(\Sigma)\le d$ (in particular, $\mathcal D=N(\theta,I_d)$) and $S\sim\mathcal D^n$,
\[
    \Ex\bigl[\|\mathcal A(S)-\theta\|_2\bigr]\le\alpha,\qquad
    \Pr\bigl[\|\mathcal A(S)-\theta\|_2\le\alpha\bigr]\ge\frac{99}{100},\qquad
    \mem_n(\mathcal A,\mathcal D)\le\frac{100d^2}{n\alpha^2}.
\]
\item For every $n\ge50/\alpha^2$, there is a randomized algorithm $\mathcal A$ such that for every distribution $\mathcal D$ on $[0,1]^d$ with mean $\theta$ (in particular, every product Bernoulli distribution on $\{0,1\}^d$) and $S\sim\mathcal D^n$,
\[
    \Ex\Bigl[\frac1d\|\mathcal A(S)-\theta\|_1\Bigr]\le\alpha,\qquad
    \Pr\Bigl[\frac1d\|\mathcal A(S)-\theta\|_1\le\alpha\Bigr]\ge\frac{99}{100},\qquad
    \mem_n(\mathcal A,\mathcal D)\le\frac{25d}{n\alpha^2}.
\]
\end{enumerate}
The probabilities and expectations are over the sample and the randomness of $\mathcal A$.
\end{proposition}
\begin{proof}
Given $S=(X_1,\ldots,X_n)$ with empirical mean $\overline X=\frac1n\sum_{i=1}^nX_i$, the algorithm draws $Z\sim N(0,\tau^2I_d)$ independently of $S$ and outputs $U=\overline X+Z$. Let $\Sigma$ be the covariance of $\mathcal D$. Then $\Ex\|\overline X-\theta\|_2^2=\operatorname{tr}(\Sigma)/n$, and therefore
\[
    \Ex\|U-\theta\|_2^2=\frac{\operatorname{tr}(\Sigma)}n+d\tau^2.
\]
Conditional on $S$, $U$ has distribution $N(\overline X,\tau^2I_d)$. Applying the variational upper bound on mutual information~\cite[Corollary~4.2]{PolyanskiyWu24-itbook} with reference distribution $N(\theta,\tau^2I_d)$ gives
\[
    \mem_n(\mathcal A,\mathcal D)
    =I(U;S)
    \le\Ex_S\bigl[\KL\bigl(N(\overline X,\tau^2I_d)\Vert N(\theta,\tau^2I_d)\bigr)\bigr]
    =\frac{\Ex\|\overline X-\theta\|_2^2}{2\tau^2}
    =\frac{\operatorname{tr}(\Sigma)}{2n\tau^2}.
\]

For the first claim, we have $\operatorname{tr}(\Sigma)\le d$ and set $\tau^2=\alpha^2/(200d)$. For $n\ge200d/\alpha^2$, we obtain $\Ex\|U-\theta\|_2^2\le d/n+d\tau^2\le\alpha^2/100$. Jensen's inequality gives $\Ex\|U-\theta\|_2\le\alpha/10\le\alpha$, Markov's inequality gives $\Pr[\|U-\theta\|_2>\alpha]=\Pr[\|U-\theta\|_2^2>\alpha^2]\le1/100$, and the information bound gives $\mem_n(\mathcal A,\mathcal D)\le d/(2n\tau^2)=100d^2/(n\alpha^2)$.

For the second claim, every coordinate of $X\sim\mathcal D$ takes values in $[0,1]$ and therefore has variance at most $1/4$, so $\operatorname{tr}(\Sigma)\le d/4$. We set $\tau^2=\alpha^2/200$. For $n\ge50/\alpha^2$, we obtain $\Ex[d^{-1}\|U-\theta\|_2^2]\le1/(4n)+\tau^2\le\alpha^2/100$. Using $d^{-1}\|x\|_1\le(d^{-1}\|x\|_2^2)^{1/2}$ for $x\in\Re^d$, Jensen's inequality gives $\Ex[d^{-1}\|U-\theta\|_1]\le\alpha/10\le\alpha$ and Markov's inequality gives $\Pr[d^{-1}\|U-\theta\|_1>\alpha]\le\Pr[d^{-1}\|U-\theta\|_2^2>\alpha^2]\le1/100$, while the information bound gives $\mem_n(\mathcal A,\mathcal D)\le(d/4)/(2n\tau^2)=25d/(n\alpha^2)$.
\end{proof}

\subsection{Selection}\label{sec:selection-tightness}

For $(m,k)$-selection (Section~\ref{sec:selection}) with $1\le k\le m$ and $0<\alpha\le1$, let $\mathcal D$ be any distribution on $[0,1]^m$ with mean $\theta$, and let $S=(X_1,\ldots,X_n)\sim\mathcal D^n$ have empirical mean $\overline X=\frac1n\sum_{i=1}^nX_i\in[0,1]^m$. Changing one record of $S$ changes each coordinate of $\overline X$ by at most $1/n$. Let $\mathcal A$ be the algorithm that applies the $(\eps_0,0)$-differentially private exponential mechanism~\cite[Section~3.4]{DworkRoth14-book} $k$ times without replacement with utility $\overline X_j$ and $\eps_0\dfn\frac4{n\alpha}\log(200km)$, and outputs the resulting $k$-element subset $\mathcal A(S)\subseteq[m]$.

By~\cite[Theorem~3.11]{DworkRoth14-book} and the union bound over the $k$ steps, with probability at least $199/200$ every step chooses a coordinate whose empirical mean is within $\frac2{n\eps_0}\log(200km)=\alpha/2$ of the largest remaining empirical mean (which is at least $\overline X_{(k)}$, since fewer than $k$ coordinates have been removed). For $n\ge\frac8{\alpha^2}\log(400m)$, Hoeffding's inequality and the union bound give $\Pr[\|\overline X-\theta\|_\infty>\alpha/4]\le1/200$, and when both events hold every $j\in\mathcal A(S)$ satisfies $\theta_j\ge\theta_{(k)}-\alpha$, so $\mathcal A$ succeeds with probability at least $99/100$. At the same time, each $(\eps_0,0)$-differentially private step is $(\eps_0^2/2)$-zero-concentrated differentially private~\cite[Proposition~1.4]{BunSteinke16-zcdp}. By adaptive composition of zero-concentrated differential privacy and the mutual-information bound on $n$ independent records~\cite[Lemma~6.2]{BunSteinke16-zcdp}, we obtain
\[
    \mem_n(\mathcal A,\mathcal D)=I(\mathcal A(S);S)\le\frac12nk\eps_0^2=\frac{8k\log^2(200km)}{n\alpha^2}=O\Bigl(\frac{k\log^2m}{n\alpha^2}\Bigr).
\]
When $k\le m^{1-c}$ for a constant $c>0$, we have $\log m=O(\log(m/k))$, matching the lower bound of Theorem~\ref{thm:selection-memorization} up to a constant factor.

\subsection{Rank-one Gaussian PCA}\label{sec:pca-tightness}

We consider the rank-one Gaussian model of Section~\ref{sec:pca}, where $\mathcal P_v=N(0,I_d+\gamma vv^\top)$ for $v\in\mathbb S^{d-1}$ and the loss is $L_v(\Pi)=\gamma(1-v^\top\Pi v)$. We show that the memorization lower bound of Theorem~\ref{thm:pca-memorization} is tight up to an absolute constant factor when $n\ge C_0d/(\gamma\alpha)$. The algorithm computes an empirical principal direction, randomizes its sign, adds isotropic Gaussian noise, and outputs the projector onto the resulting direction. Randomizing the sign ensures that the distribution of the noisy vector depends only on the empirical projector, allowing us to bound the information without choosing a consistent orientation for the empirical eigenvector.

\begin{proposition}\label{prop:pca-memorization-upper}
There are absolute constants $C_0,C_1>0$ such that for every $d\ge2$, $0<\gamma\le1$, $0<\alpha\le\gamma$, and $n\ge C_0d/(\gamma\alpha)$, there is a randomized algorithm $\mathcal A$ that outputs a rank-one orthogonal projector and, for every $v\in\mathbb S^{d-1}$ and $S\sim\mathcal P_v^n$, satisfies
\begin{align*}
    \Pr\bigl[L_v(\mathcal A(S))\le\alpha\bigr]&\ge\frac{99}{100},\\
    \Ex\bigl[L_v(\mathcal A(S))\bigr]&\le\alpha,\\
    \mem_n(\mathcal A,\mathcal P_v)&\le C_1\frac{d^2}{n\gamma\alpha}.
\end{align*}
The probability and expectation are over the sample and the randomness of $\mathcal A$.
\end{proposition}
\begin{proof}
Let $\widehat\Sigma=\frac1n\sum_{i=1}^nX_iX_i^\top$, and let $\widehat v$ be a unit eigenvector corresponding to its largest eigenvalue (breaking ties arbitrarily), and write $\widehat\Pi=\widehat v\widehat v^\top$. Since $\|\Sigma_v\|_{\mathrm{op}}=1+\gamma\le2$ and the gap between the two largest eigenvalues of $\Sigma_v$ is $\gamma$, the covariance moment bound~\cite[Corollary~2]{KoltchinskiiLounici14-covariance} and the Davis--Kahan theorem~\cite[Theorem~2]{YuWS15-davis-kahan} imply that there is an absolute constant $K\ge1$ such that, for $n\ge d$ and every $v\in\mathbb S^{d-1}$,
\begin{equation}\label{eq:pca-empirical-error}
    \Ex\bigl[1-(\widehat v^\top v)^2\bigr]\le\frac{Kd}{n\gamma^2}.
\end{equation}

We set $\tau^2=\alpha/(1600\gamma d)$. Independently of the sample, we draw a uniform sign $B\in\{-1,1\}$ and $G\sim N(0,I_d)$, independently of each other, form $Y=B\widehat v+\tau G$, and output
\[
    \mathcal A(S)=\frac{YY^\top}{\|Y\|_2^2}
\]
(or a fixed rank-one projector on the probability-zero event $Y=0$).

We first bound the loss. For every unit vector $a$ and nonzero vector $y$, the triangle inequality gives $\|y/\|y\|_2-a\|_2\le2\|y-a\|_2$ (since $\|y/\|y\|_2-y\|_2=|\|y\|_2-1|\le\|y-a\|_2$), and for unit vectors $u,a$ we have $\|uu^\top-aa^\top\|_{\mathrm F}^2=2(1-(u^\top a)^2)\le2\|u-a\|_2^2$. Applying both inequalities with $a=B\widehat v$ gives $\|\mathcal A(S)-\widehat\Pi\|_{\mathrm F}^2\le8\tau^2\|G\|_2^2$. By the expression for the loss in eq.~\eqref{eq:pca-loss}, the inequality $\|\mathcal A(S)-vv^\top\|_{\mathrm F}^2\le2\|\widehat\Pi-vv^\top\|_{\mathrm F}^2+2\|\mathcal A(S)-\widehat\Pi\|_{\mathrm F}^2$, and eq.~\eqref{eq:pca-empirical-error}, we get that
\begin{align*}
    \Ex\bigl[L_v(\mathcal A(S))\bigr]
    &\le2\Ex\bigl[L_v(\widehat\Pi)\bigr]+\gamma\,\Ex\|\mathcal A(S)-\widehat\Pi\|_{\mathrm F}^2\\
    &\le\frac{2Kd}{n\gamma}+8\gamma d\tau^2
    \le\frac\alpha{100}
\end{align*}
for $n\ge400Kd/(\gamma\alpha)$. This gives the expected-loss bound, and Markov's inequality gives $\Pr[L_v(\mathcal A(S))\le\alpha]\ge99/100$.

To bound the excess memorization, for each unit vector $a$ let
\[
    Q_a\dfn\tfrac12N(a,\tau^2I_d)+\tfrac12N(-a,\tau^2I_d).
\]
Conditional on $S$, $Y$ has distribution $Q_{\widehat v}$ (which depends on $\widehat v$ only through $\widehat\Pi$, since $Q_{\widehat v}=Q_{-\widehat v}$). Since $Q_v=Q_{-v}$, joint convexity of relative entropy and the formula for the relative entropy between Gaussians with the same covariance give
\[
    \KL(Q_a\Vert Q_v)
    \le\min_{s\in\{-1,1\}}\frac{\|a-sv\|_2^2}{2\tau^2}
    =\frac{1-|a^\top v|}{\tau^2}
    \le\frac{1-(a^\top v)^2}{\tau^2}.
\]
For fixed $v$, data processing and the variational upper bound on mutual information~\cite[Corollary~4.2]{PolyanskiyWu24-itbook}, applied with reference distribution $Q_v$, give
\[
    \mem_n(\mathcal A,\mathcal P_v)
    =I(\mathcal A(S);S)
    \le I(Y;S)
    \le\Ex_S\bigl[\KL(Q_{\widehat v}\Vert Q_v)\bigr]
    \le\frac{Kd}{n\gamma^2\tau^2}
    =1600K\frac{d^2}{n\gamma\alpha},
\]
where the last inequality uses the bound on $\KL(Q_a\Vert Q_v)$ and eq.~\eqref{eq:pca-empirical-error}. Thus the claims hold with $C_0=400K$ and $C_1=1600K$.
\end{proof}

\section{Discussion}\label{sec:discussion}

A natural question is whether this approach can also give the optimal dependence on the replicability parameter as it tends to zero. The agreement test bounds the information by $2\rho+\rho\log(1/\rho)$, and therefore it gives lower bounds that grow as $1/(\rho\log(1/\rho))$ (and as $1/\rho$ with the majority of three runs) rather than with the inverse-square dependence known for mean estimation~\cite{HopkinsIKLY24-replicability}. Similarly, our lower bounds for approximate differential privacy require $\delta(d+\log(1/\delta))$ to be at most a small constant times $\eps^2$ (with $m$ in place of $d$ for selection), and they do not capture the dependence on $\delta$ of the fingerprinting lower bounds~\cite{SteinkeUllman15-pure-approx}. A natural direction for future work is to refine the comparison between the memorization lower bounds and the information upper bounds so that it recovers these dependencies without losing the simplicity of the argument.

Another natural direction is to extend our SDPI approach for PCA to other estimation problems where the unknown parameter enters through the covariance rather than the mean, such as general Gaussian covariance estimation. We leave these questions for future work.

\appendix

\section{Proofs of the information bounds for private algorithms}\label{app:privacy-information}

In this appendix we prove Propositions~\ref{prop:discrete-privacy} and~\ref{prop:finite-output-privacy}. Both proofs start with the standard reduction to a single record (see, e.g.,~\cite[Proposition~C.1]{BrownBFST21-memorization}). We write $S=(X_1,\ldots,X_n)$ and $X_{<i}=(X_1,\ldots,X_{i-1})$. By the chain rule,
\[
    I(\mathcal A(S);S)=\sum_{i=1}^n I(\mathcal A(S);X_i\mid X_{<i}).
\]
For a fixed prefix $x_{<i}$, the record $X_i$ has distribution $\mathcal D$, and given $X_i=x$ the output has the distribution of $\mathcal A(x_{<i},x,X_{>i})$ with $X_{>i}\sim\mathcal D^{n-i}$. Integrating the privacy inequality over the suffix, we get that this channel from one record to the output is $(\eps,\delta)$-differentially private, and it takes values in the same set as $\mathcal A$. Therefore it suffices to prove both propositions for $n=1$.

Let $X\sim\mathcal D$, let $P_x$ be the output distribution on input $x$, and let $Q=\Ex_X[P_X]$ be the distribution of the output. Then $I(\mathcal A(X);X)=\Ex_X[\KL(P_X\Vert Q)]$. Averaging the privacy inequalities for the pairs $(x,x')$ and $(x',x)$ over $x'\sim\mathcal D$ gives that for every $x$ and every event $E$,
\begin{equation}\label{eq:privacy-marginal}
    P_x(E)\le e^\eps Q(E)+\delta
    \quad\text{and}\quad
    Q(E)\le e^\eps P_x(E)+\delta .
\end{equation}

\begin{proof}[Proof of Proposition~\ref{prop:discrete-privacy}]
We fix $x$ with $q_x\dfn\Pr[X=x]>0$ and write $P=P_x$. Since $Q\ge q_xP$, the density $p\dfn\ud P/\ud Q$ satisfies $p\le1/q_x$, and therefore $f\dfn\log p$ is at most $L_x\dfn\log(1/q_x)$. By eq.~\eqref{eq:privacy-marginal} for the events $\{p>e^\eps\}$ and $\{e^\eps p<1\}$,
\[
    m\dfn\Ex_Q\bigl[(p-e^\eps)_+\bigr]\le\delta
    \quad\text{and}\quad
    m'\dfn\Ex_Q\bigl[(1-e^\eps p)_+\bigr]\le\delta .
\]
We split the relative entropy at $\eps$:
\[
    \KL(P\Vert Q)=\Ex_P\bigl[\min\{f,\eps\}\bigr]+\Ex_P\bigl[(f-\eps)_+\bigr].
\]

For the second term, we let $W=(f-\eps)_+$ and $a=(L_x-\eps)_+$, so that $0\le W\le a\le L_x$. Note that $m=\Ex_P[(1-e^{\eps-f})_+]=\Ex_P[1-e^{-W}]$. The function $w\mapsto(1+a)(1-e^{-w})-w$ is concave, vanishes at $0$ and is nonnegative at $a$ since $e^a\ge1+a$. Therefore $w\le(1+a)(1-e^{-w})$ for all $w\in[0,a]$, and we obtain that
\[
    \Ex_P\bigl[(f-\eps)_+\bigr]=\Ex_P[W]\le(1+a)\,\Ex_P\bigl[1-e^{-W}\bigr]=(1+a)m\le\delta(1+L_x).
\]

The first term is at most $\eps$. To show that it is also at most $\eps\tanh(\eps/2)+(1+\eps)\delta$, we let $\nu$ and $\mu$ be the measures with densities $\min\{p,e^\eps\}$ and $\min\{1,e^\eps p\}$ with respect to $Q$. Their total masses are $1-m$ and $1-m'$, respectively. Both densities vanish exactly where $p=0$, and elsewhere $e^{-\eps}\le\ud\mu/\ud\nu\le e^\eps$. On $\{p>e^\eps\}$ we have that $p\min\{f,\eps\}=\eps e^\eps+\eps(p-e^\eps)$. Therefore, using $\ud\mu/\ud Q\le1$, we get that
\[
    \Ex_P\bigl[\min\{f,\eps\}\bigr]=\int\log\frac{\ud\nu}{\ud Q}\,\ud\nu+\eps m\le\int\log\frac{\ud\nu}{\ud\mu}\,\ud\nu+\eps m .
\]
On $[e^{-\eps},e^\eps]$ the convex function $t\mapsto-\log t$ lies below its chord $t\mapsto\eps-\frac{\eps}{\sinh\eps}(t-e^{-\eps})$. Applying this to $t=\ud\mu/\ud\nu$ we get that
\begin{align*}
    \int\log\frac{\ud\nu}{\ud\mu}\,\ud\nu+\eps m
    &\le\eps(1-m)-\frac{\eps}{\sinh\eps}\bigl((1-m')-e^{-\eps}(1-m)\bigr)+\eps m\\
    &=\eps\,\frac{(1-m)\cosh\eps-(1-m')}{\sinh\eps}+\eps m\\
    &\le\eps\tanh(\eps/2)+\frac{\eps}{\sinh\eps}\,m'+\eps m\\
    &\le\eps\tanh(\eps/2)+(1+\eps)\delta,
\end{align*}
where the second inequality drops the term $-\eps m\cosh\eps/\sinh\eps$ and uses $(\cosh\eps-1)/\sinh\eps=\tanh(\eps/2)$, and the last one uses $m,m'\le\delta$ and $\eps\le\sinh\eps$.

Combining the two bounds we get that $\KL(P_x\Vert Q)\le\min\{\eps,\eps\tanh(\eps/2)+(1+\eps)\delta\}+\delta(1+L_x)$. Since $\Ex_X[L_X]=H(\mathcal D)$, averaging over $X\sim\mathcal D$ gives the claim for $n=1$. The simplified bound for $\eps\le1$ (eq.~\eqref{eq:discrete-privacy-information}) follows from $\tanh(\eps/2)\le\eps/2$ and $1+\eps\le2$.
\end{proof}

\begin{proof}[Proof of Proposition~\ref{prop:finite-output-privacy}]
By the two-sided comparison of $P_x$ with $Q$ (eq.~\eqref{eq:privacy-marginal}), the channel $x\mapsto P_x$ is a deletion $(\eps,\delta)$-differentially private local randomizer with reference distribution $Q$~\cite[Definition~3.6]{FeldmanMT21-clones}. Therefore, by~\cite[Lemma~3.7]{FeldmanMT21-clones}, for every $x$ there is a distribution $\widetilde P_x$ on the same set of outputs such that $\TV(P_x,\widetilde P_x)\le\delta$ and $e^{-\eps}Q\le\widetilde P_x\le e^\eps Q$. Let $Y$ and $\widetilde Y$ be the outputs of the channels $x\mapsto P_x$ and $x\mapsto\widetilde P_x$ on input $X$. The mutual information $I(\widetilde Y;X)$ is at most $\Ex_X[\KL(\widetilde P_X\Vert Q)]$~\cite[Corollary~4.2]{PolyanskiyWu24-itbook}, and the relative entropy between distributions that are within a factor $e^\eps$ of each other is at most $\eps^2/2$~\cite[Remark~3.4]{BunSteinke16-zcdp}. Therefore $I(\widetilde Y;X)\le\eps^2/2$.

We may assume that $\delta\le1/2$, since otherwise the claimed bound exceeds $\log M\ge I(Y;X)$. For distributions $P,P'$ on a set of size at most $M$ with $\TV(P,P')\le\delta\le1-1/M$, continuity of entropy~\cite[Exercise~I.20]{PolyanskiyWu24-itbook} gives $|H(P)-H(P')|\le\hbin(\delta)+\delta\log M$, since $t\mapsto\hbin(t)+t\log(M-1)$ is nondecreasing on $[0,1-1/M]$. This applies to $P_x$ and $\widetilde P_x$ for every $x$, and, by convexity of the total variation distance, to the distributions of $Y$ and $\widetilde Y$. Therefore
\[
    I(Y;X)=H(Y)-H(Y\mid X)\le H(\widetilde Y)-H(\widetilde Y\mid X)+2\hbin(\delta)+2\delta\log M\le\frac{\eps^2}{2}+2\hbin(\delta)+2\delta\log M. \qedhere
\]
\end{proof}

\section{Higher-confidence agreement test}\label{app:boosted}

In this appendix we show that repeating the agreement test of Theorem~\ref{thm:agreement-test} $L$ times with fresh samples and fresh seeds, and outputting the first value on which the two runs agree, reduces the failure probability to $\rho_0^L+\beta/(1-\rho_0)$ for any $\rho_0\in[\rho,1)$. The sample size grows linearly with the number of trials, but the information about the sample remains bounded by a constant that depends only on $\rho_0$.
\begin{theorem}\label{thm:agreement-boosted}
Under the assumptions of Theorem~\ref{thm:agreement-test}, let $\rho\le\rho_0<1$. Then for every positive integer $L$ there is an algorithm $\mathcal A^\star$ using $2Ln$ samples such that for every $\mathcal D\in\mathcal P$ and $S\sim\mathcal D^{2Ln}$,
\begin{align*}
    \Pr[\mathcal A^\star(S)\notin\Good(\mathcal D)]&\le\rho_0^L+\frac{\beta}{1-\rho_0},\\
    I(\mathcal A^\star(S);S)&\le1+\log\frac1{1-\rho_0}+\frac2{e(1-\rho_0)}.
\end{align*}
In particular, $\mem_{2Ln}(\mathcal A^\star,\bP)\le1+\log\frac1{1-\rho_0}+\frac2{e(1-\rho_0)}$ for every average-case problem $\bP=(\mathcal P_\theta)_{\theta\sim\Psi}$ with $\mathcal P_\theta\in\mathcal P$ for every $\theta$ in the support of $\Psi$.
\end{theorem}
\begin{proof}
The algorithm $\mathcal A^\star$ splits $S$ into $L$ blocks of $2n$ samples, draws independent seeds $R=(R_1,\ldots,R_L)$, and runs the agreement test of Theorem~\ref{thm:agreement-test} on the $j$-th block with seed $R_j$. Let $Z_j$ be the output of the $j$-th test and let $J$ be the index of the first test that does not abstain. If all $L$ tests abstain, we set $J=L+1$ and $Z_{L+1}=\bot$. The algorithm $\mathcal A^\star$ outputs $Z_J$.

The tests are independent and identically distributed. Each of them abstains with probability $a\dfn\Pr[\mathcal A(S_1;R_1)\neq\mathcal A(S_2;R_1)]\le\rho\le\rho_0$, where $S_1,S_2$ are the two halves of the first block. A test that does not abstain outputs a value outside $\Good(\mathcal D)$ only if the first of its two runs fails, which happens with probability at most $\beta$. The output of $\mathcal A^\star$ fails if all $L$ tests abstain or if, for some $j\le L$, the first $j-1$ tests abstain and the $j$-th test outputs a value outside $\Good(\mathcal D)$. Therefore the failure probability is at most
\[
    a^L+\sum_{j=1}^La^{j-1}\beta\le\rho_0^L+\frac{\beta}{1-\rho_0}.
\]

To bound the information we use the notation of the proof of Theorem~\ref{thm:agreement-test}. For a seed $r$, $p_r(y)=\Pr[\mathcal A(S_1;r)=y]$ and $\nu(r)=\sum_yp_r(y)^2$ is the probability that the test with seed $r$ does not abstain. The seeds are independent of $S$, and the output of $\mathcal A^\star$ is determined by $(J,Z_J)$. Therefore
\[
    I(\mathcal A^\star(S);S)\le I(\mathcal A^\star(S);S\mid R)\le H(J,Z_J\mid R)=H(J\mid R)+H(Z_J\mid J,R).
\]

For the first term we use $H(J\mid R)\le H(J)$. Conditionally on $R$ the tests abstain with different probabilities $1-\nu(R_j)$, but unconditionally they abstain independently with probability $a$ each. Thus $J$ has the distribution of $\min\{G,L+1\}$, where $G$ is a geometric random variable on $\{1,2,\ldots\}$ with success probability $1-a$. It follows that
\[
    H(J)\le H(G)=\frac{\hbin(a)}{1-a}=\log\frac1{1-a}+\frac{a}{1-a}\log\frac1a\le1+\log\frac1{1-a}\le1+\log\frac1{1-\rho_0},
\]
where we used that $\log(1/a)\le(1-a)/a$.

For the second term, conditional on $R$ the tests are independent, and
\[
    \Pr[J=j\mid R]=\nu(R_j)\prod_{i<j}\bigl(1-\nu(R_i)\bigr)
\]
for $j\le L$. Given $R$ and $J=j\le L$, the output $Z_j$ has distribution $\widetilde p_{R_j}$, where $\widetilde p_r(y)=p_r(y)^2/\nu(r)$, and given $J=L+1$ it is equal to $\bot$. We have that
\[
    \nu(r)H(\widetilde p_r)=\nu(r)\log\nu(r)+\sum_y2p_r(y)^2\log\frac1{p_r(y)}\le\frac2e,
\]
where we used that $\nu(r)\log\nu(r)\le0$ and bounded the sum as in the proof of Theorem~\ref{thm:agreement-test}. The seeds are independent and $\Ex[1-\nu(R_i)]=a$, and therefore
\begin{align*}
    H(Z_J\mid J,R)&=\sum_{j=1}^L\Ex_R\Bigl[\nu(R_j)H(\widetilde p_{R_j})\prod_{i<j}\bigl(1-\nu(R_i)\bigr)\Bigr]\\
    &=\sum_{j=1}^La^{j-1}\,\Ex_{R_1}\bigl[\nu(R_1)H(\widetilde p_{R_1})\bigr]\le\frac2{e(1-\rho_0)}.
\end{align*}
Combining the two terms gives the bound on $I(\mathcal A^\star(S);S)$. As in the proof of Theorem~\ref{thm:agreement-test}, $\mathcal A^\star$ does not depend on $\mathcal D$, and averaging the bound over the prior gives the bound on $\mem_{2Ln}(\mathcal A^\star,\bP)$.
\end{proof}

\printbibliography

\section*{AI Usage Disclosure}
The authors formulated the question, developed the approach, established the lower bounds for mean estimation and selection and upper bounds on excess memorization for replicable algorithms. The initial version of the SDPI used in our PCA lower bound was found by ChatGPT Astra 6. Parts of writing and simple proof details were done through an iterative process in which AI  generated details of proofs and wrote parts of the prose based on author-provided guidance and structure. The resulting text was also extensively edited and proofread by the authors. The authors take full responsibility for the content of this paper.

\end{document}